%% file: main.tex
\documentclass{article}

 \usepackage[preprint]{neurips_2026}

\usepackage[utf8]{inputenc} 
\usepackage[T1]{fontenc}    
\usepackage{hyperref}       
\usepackage{url}            
\usepackage{booktabs}       
\usepackage{amsfonts}       
\usepackage{nicefrac}       
\usepackage{microtype}      
\usepackage{xcolor}         
\usepackage{amsmath}
\usepackage{multirow}
\usepackage{caption}
\usepackage{graphicx}
\usepackage{booktabs}
\usepackage{svg}
\usepackage{color, colortbl}
\usepackage{wrapfig}

\definecolor{Gray}{gray}{0.9}
\setcitestyle{square,numbers}
\setcitestyle{citesep={,}}
\newcommand{\y}{\mathbf{y}}
\newcommand{\X}{\mathbf{X}}
\newcommand{\Y}{\mathbf{Y}}
\newcommand{\cov}{\mathbf{X}\mathbf{X}^T}
\newcommand{\bbeta}{\mathbf{\beta}}
\newcommand{\beps}{\mathbf{\epsilon}}
\newcommand{\seps}{\sigma_{\mathbf{\epsilon}}}
\newcommand{\sbeta}{\sigma_{\mathbf{\beta}}}
\newcommand{\Kx}{\mathbf{K_x}}
\newcommand{\Ky}{\mathbf{K_y}}

\newcommand{\Kxdc}{\mathbf{\Bar{K}_x}}

\newcommand{\Kydc}{\mathbf{\Bar{K}_y}}

\DeclareMathOperator{\tr}{tr}
\DeclareMathOperator{\dcov}{dCov^2}

\title{Comparing Neural Network Representations with Bayesian Prior Predictive Distributions}

\author{%
  Sezan Oral\\
  Department of Behavioral and Cognitive Sciences\\
  University of Luxembourg\\
  Esch-sur-Alzette, Luxembourg, L-4366\\
  \texttt{\href{mailto:sezan.oral@uni.lu}{sezan.oral@uni.lu}}
  \And
  Heiko H. Schütt\\
  Department of Behavioral and Cognitive Sciences\\
  University of Luxembourg\\
  Esch-sur-Alzette, Luxembourg, L-4366\\
  \texttt{\href{mailto:heiko.schutt@uni.lu}{heiko.schutt@uni.lu}}
}

\begin{document}
\maketitle

\begin{abstract}
How best to compare internal representations of neural networks remains a highly relevant unresolved question, even though numerous similarity measures have been proposed. Here, we extend and extensively evaluate a new measure based on a Bayesian perspective on linear readouts called BayesCompare. BayesCompare compares the prior predictive distributions of linear readouts from the representations using metrics or divergences for probability distributions. We evaluated BayesCompare with a suite of experiments using 6 popular architectures trained on ImageNet-1k, comparing BayesCompare against a wide range of existing methods, including Representational Similarity Analysis (RSA) and Centered Kernel Alignment (CKA). First, we quantify each method's ability to retrieve the corresponding layer from five instances of the same architecture. All methods can retrieve layers to some extent, but some metrics within BayesCompare improve layer retrieval over all existing methods. Second, we confirm that BayesCompare preserves the gradual change between representations throughout the network resulting from incremental operations of layers, to a similar extent as the existing methods. Third, we measure the methods' consistency under different random image sets and set sizes. All BayesCompare metrics provide highly reliable results even with only 50 input images, whereas RSA shows the lowest consistency. Fourth, we measure the correspondence between representational and functional similarity, measured by the similarity of linear probe predictions. Here, BayesCompare performs similarly to existing methods, but Jaccard distance and unbiased CKA perform noticeably better. We also analyze the effects of rank transformation and assess the agreement between all metrics. BayesCompare metrics are closely aligned with each other, but distinct from existing methods, suggesting that BayesCompare captures a different aspect of representational similarity. Overall, these results establish BayesCompare as an effective way of measuring representational similarity and provide substantial insights into the performance of other representational comparison methods. We provide a Python package to apply BayesCompare.
\end{abstract}

\section{Introduction}
\label{sec:introduction}
Deep learning models are highly successful for machine learning applications and as models of brain processing, motivating efforts to better understand their internal processing. In particular, comparing internal representations to each other can help us understand the learning dynamics of networks \cite{morcos2018insights}, the effects of architectural or training decisions \cite{raghu2021vision, mehrer2018beware, nguyen2020wide}, network robustness \cite{jones2022if, cianfarani2022understanding, hoak2025alignment}, and enable training networks with knowledge distillation \cite{wang2021knowledge, passalis2018learning}. Although various methods have been proposed to compare representations, the debate over which methods should be used is ongoing.

Here, we expand and extensively test BayesCompare \footnote{The toolbox, along with its documentation and examples, is publicly available at: \url{https://github.com/Schuett-lab/BayesCompare}.}, a Bayesian approach to compare neural network representations based on linear readouts theoretically introduced in \cite{schutt2025bayesian_ccn}. Building upon \cite{schutt2025bayesian_ccn}, this work provides the full framework and extensive evaluation of the purely theoretical analysis. Linear readouts (or linear probes) are well-established and widely used tools in both machine learning \cite{alain2016understanding, boix2022gulp} and as encoding models in neuroscience \cite{naselaris2011encoding}. BayesCompare applies a Bayesian treatment to this readout from the neural network, which results in a prior predictive distribution that we can compare between representations. BayesCompare has a single free parameter controlling the signal-to-noise ratio, which ultimately determines the scale of the distances. Additionally, we can choose a metric or divergence for comparing the prior predictive distributions.

To test BayesCompare against existing methods for comparing DNN representations and to guide the choice of signal-to-noise ratio and comparison metric, we require criteria for what makes a good comparison method. Here, we consider four such criteria: First, we evaluate \textbf{\emph{layer retrieval}}, which is the most commonly used criterion in the literature \cite{kornblith2019similarity, Raghu2017SVCCASV, morcos2018insights, ding2021grounding}. This criterion evaluates a method's ability to match layers between instances of the same architecture, trained with only minor variations, such as different random seeds or learning rates. Second, \cite{klabunde2025resi} proposes to evaluate \textbf{\emph{layer monotonicity}}, which tests whether the incremental changes made by consecutive layers yield gradual changes in the tested dissimilarity. Third, going beyond the tests proposed in the literature, we test the \textbf{\emph{consistency}} across image sets. This notion of consistency is similar to the reliability criterion for metrics in neuroscience, which measures how stable distances are across noisy observations \cite{walther2016}. However, our consistency measures whether a method yields similar results for different random sets of inputs and different set sizes. Fourth, we \textbf{\textit{ground representational similarity with functional similarity}} by measuring how correlated the representational similarities are with the downstream usability of that representation, similar to \cite{ding2021grounding} and \cite{klabunde2025resi}. We compute the rank correlation between the agreement of layers' predictions on an out-of-distribution (OOD) dataset and their representational similarity.

In extensive tests on a range of six modern vision network architectures trained on ImageNet, we find that BayesCompare yields favorable results across all four criteria, while all existing methods perform substantially worse in at least one of the criteria. Additionally, we find that rank-transforming dissimilarities profoundly affects results, highlighting that monotone transformations of the dissimilarities are not benign. Our results demonstrate that BayesCompare offers a distinct perspective on comparisons between representations and improvements over the existing approaches.

\section{Related Work}
\label{sec:related_work}
Many methods for comparing representations in deep neural networks (DNNs) have been proposed, which we can split into similarity-based methods and methods based on mappings between representations, even though there are important connections between these two approaches \cite{diedrichsen2017, diedrichsen2021, harvey2024duality}. 

\paragraph{Similarity based methods.} The classic similarity-based method from neuroscience is Representational Similarity Analysis (RSA), which computes a Representational Dissimilarity Matrix (RDM) and compares this matrix between representations \cite{kriegeskorte2008representational}. RSA contains many variations, which use different measures to compare  original activation patterns and RDMs, respectively \cite{walther2016}. RSA has recently been extended with more statistically efficient methods \cite{diedrichsen2021, schutt2023a}. The default method from machine learning is Centered Kernel Alignment (CKA) \cite{kornblith2019similarity}, of which the linear version is by far the most commonly used. Despite its wide use, linear CKA has been shown to be biased by feature dimensionality \cite{murphy2024correcting}. Hence, a version of it based on an unbiased HSIC estimator was proposed \cite{szekely2014partial}. An additional classical measure of relatedness from information theory is the distance correlation \cite{szekely_measuring_2007}. To create a more topological view, the Jaccard coefficient between neighborhood graphs can be used to compare representations \cite{wang_towards_2020}, which performed best for vision models in a recent benchmark \cite{klabunde2025resi}. Finally, Normalized Bures Similarity (NBS) \cite{tang2020similarity} is a dissimilarity-based method which is equivalent \cite{harvey2024duality} to orthogonal Procrustes analysis \cite{williams2021generalized}, a fitting-based method.

\paragraph{Fitting based methods.} The most classical fitting-based methods are based on canonical correlation analysis \cite{cca_base, Raghu2017SVCCASV, morcos2018insights}, which employs linear models to map between representations. Later methods aim to reduce the flexibility of the mapping to better discriminate representations: Generalized shape metrics \cite{williams2021generalized} measure the distance after one of the representations is transformed to minimize the distance. As acceptable transformations, the set of rotations is most commonly chosen to yield orthogonal Procrustes analysis. The SoftMatching distance goes even further and allows only a softened version of permutation to align representations \cite{khosla2024soft}. Looking at differences between readouts instead, GULP provides another method for comparing representations \cite{boix2022gulp}, which also has a similarity-based equivalent when the readout is expressed using kernel methods.

\paragraph{Benchmarks.} Aiming to reduce the methods zoo, some recent efforts concentrated on benchmarking and analyzing comparison methods instead of proposing new methods \cite{ding2021grounding, cloos2024framework, klabunde2025resi, avitan}. These comparisons are typically run with smaller networks that we use here, but reveal some consistent results: First, CCA-based metrics are suboptimal for comparing DNN representations \cite{kornblith2019similarity, klabunde2025resi, avitan}, because methods that allow less flexible mappings generally perform better. In the most recent large-scale evaluations, Jaccard distance of neighborhood graphs emerged as the best-performing metric for vision models in \cite{klabunde2025resi}. 

\begin{figure}
\begin{center}
    \includegraphics[width=\columnwidth]{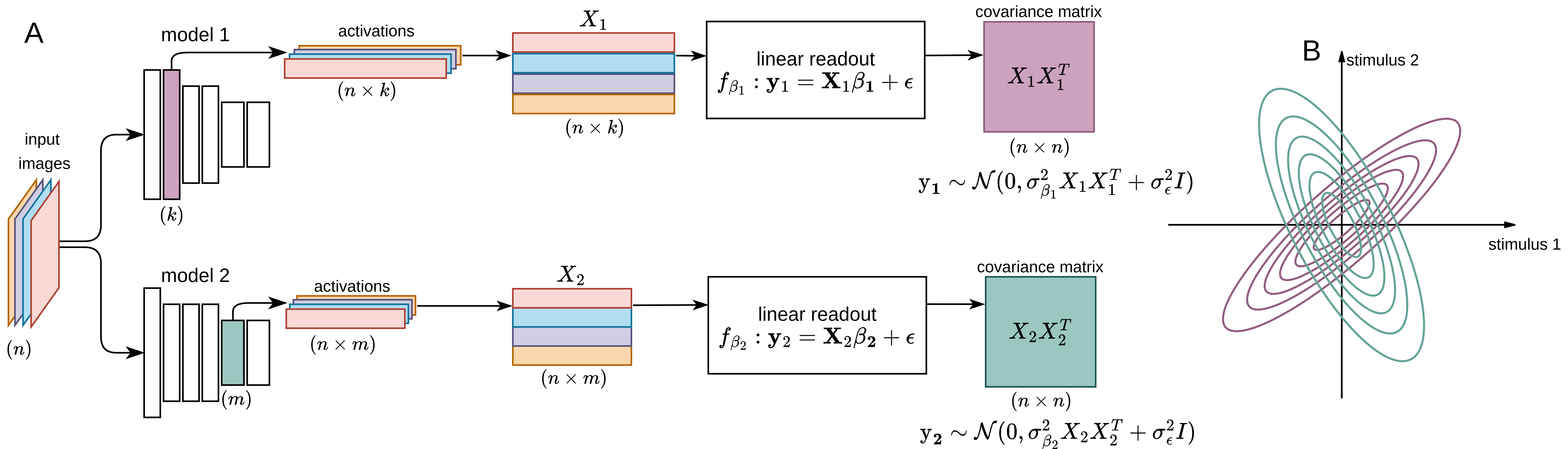}
  \end{center}
  \caption{Illustration of the BayesCompare method for comparing representations from two neural networks. A) Predictive prior distributions are obtained from model activations, using a list of stimuli with $n$ images. B) Example prior predictive distributions, $\y_1$ and $\y_2$, if $n=2$ images were used to obtain the representations.}
  \label{fig:framework_illustration}
\end{figure}

\section{BayesCompare Framework}
\label{sec:bayescompare_framework}

Suppose that we are interested in the representation in a deep neural network layer with $k$ neurons for a list of $n$ stimuli. The activities of these neurons can be formed into a matrix  $\X \in \mathbb{R}^{n \times k}$. A linear readout function $f_{\bbeta}$ maps these activities $\X$ to a vector of scalar outputs for each stimulus $\y$ with the following relation:
\begin{equation}
    \y= \X \bbeta + \beps \hspace{2em} \beps \sim \mathcal{N}(0, \sigma^2_\epsilon I),
    \label{eq:linear-model}
\end{equation}
where the noise $\epsilon$ is assumed to be iid. Gaussian. Adopting a Bayesian view on this linear readout, we define a zero-mean Gaussian prior over the weights $\bbeta \sim \mathcal{N}(0, \sbeta^2 I)$. With this prior choice, the linear readout function becomes $\ell_2$-regularized. This ridge regression model predicts a Gaussian distribution for the observed outcomes,
\begin{equation}
\y \sim \mathcal{N}(0, \sbeta^2 \cov + \seps^2 I).
    \label{eq:output_dist}
\end{equation}
We call this joint distribution over the outputs for a given list of inputs the prior predictive distribution. We can compute this prior predictive distribution for each representation, as shown in Figure \ref{fig:framework_illustration}. Then, to compare model representations, we compute the pairwise distance between layers’ prior predictive distributions using a distance or divergence.  

\paragraph{Metrics of BayesCompare.} To compute the distance between the prior predictive distributions, we consider 6 metrics, where 4 are proper distances: Jensen-Shannon Distance, the square root of Jensen-Shannon Divergence (JSD)\cite{jsd_source_Sibson1969InformationR, JSD_endres_new_2003}, Total Variation Distance (TVD), 2-Wasserstein \cite{wasserstein_source_kantorovich1960mathematical, peyre2019computational} and Hellinger (Jeffreys-Matusita) \cite{hellinger_source_hellinger1909neue,pardo2018}, while symmetrized Kullback-Leibler (KL) \cite{kullback1951information} and Bhattacharyya \cite{bhattacharyya1943measure, kashyap2019perfect} are divergences. See the Appendix~\ref{sec:bayescompare_measures} for the definitions.

\paragraph{Parameters of Readout Function.} There are two parameters in our ridge-regularized linear readout function to be set: $\sbeta^2$ and $\seps^2$. To make our method independent from the overall scale of the representations, we rescale the predictions such that the average variance of a single prediction is 1 and its total variance corresponds to the number of images $n$, i.e. such that $\operatorname{tr}\left(\sbeta^2 \cov + \seps^2 I\right)=n$. This yields $\sbeta^2 = n (1-\seps^2) \left( \operatorname{tr}\left(\cov\right) \right)^{-1}$.

With constant $\seps$, predictive distributions become more dissimilar as the number of images grows. This is not desirable, as we prefer finding similar values with different sample sizes and need to keep distances within an intermediate range so that bounded metrics like JSD, TVD, and Hellinger remain informative. Therefore, we increase the noise variance, $\seps^2$, to counteract this scale change due to the number of images. We set $\seps^2 = \frac{bn}{1+bn}$, introducing a signal-to-noise tradeoff parameter $b$, which determines the overall sensitivity of the analysis. This corresponds to a constant signal variance and a proportional relationship between noise variance and the number of images used after normalization. As measurement variance typically decreases inversely with the number of repeated measurements, this corresponds to the expected behavior if we planned measurements with a fixed budget distributed equally over the images. With these settings, the variance of the prior predictive distribution, $\Sigma_{\y}$, becomes:
\vspace{-3mm}
\begin{equation}
\label{eq:pred_dist_w_b}
\Sigma_{\y} = \frac{1}{1+bn}\frac{n\cov}{\operatorname{tr} (\cov)} + \frac{bn}{1+bn} I.
\end{equation}
We explore how different values of $b$ affect the performance of our metrics in finding similar representations in Experiment 1 and provide guidance on choosing this value (see Appendix~\ref{sec:distance_matrices} Fig.~\ref{fig:noise_effects} for example comparison matrices). The second experiment guides metric selection based on their ability to retain gradual representational changes across neighboring layers. In our third experiment, we investigate the effects of different $n$ values on the consistency of the metrics. There, we confirm that the trade-off term provides a more stable outcome for our metrics, as shown in Figure~\ref{fig:exp3_consistency_results}.

\paragraph{Equivalent Representations.} As we use divergences or distances to compare prior predictive distributions, representations are equivalent if and only if they induce the same prior predictive distribution. Since all predictions are zero-mean Gaussian distributions, this is true if and only if the covariance matrices of the prior predictive distributions are equal, i.e. if and only if their trace-normalized covariance matrices are equal. Thus, BayesCompare is invariant to overall rescaling and to unitary transformations of the representations, see Appendix \ref{sec:equivalence_classes}. In contrast to existing methods like CKA or RSA, BayesCompare is not invariant to shifts of the representation, as the predicted variances for responses preserve the information how far each representation was away from the origin.

\begin{figure}
\makebox[\textwidth][c]{\includegraphics[width=\columnwidth]{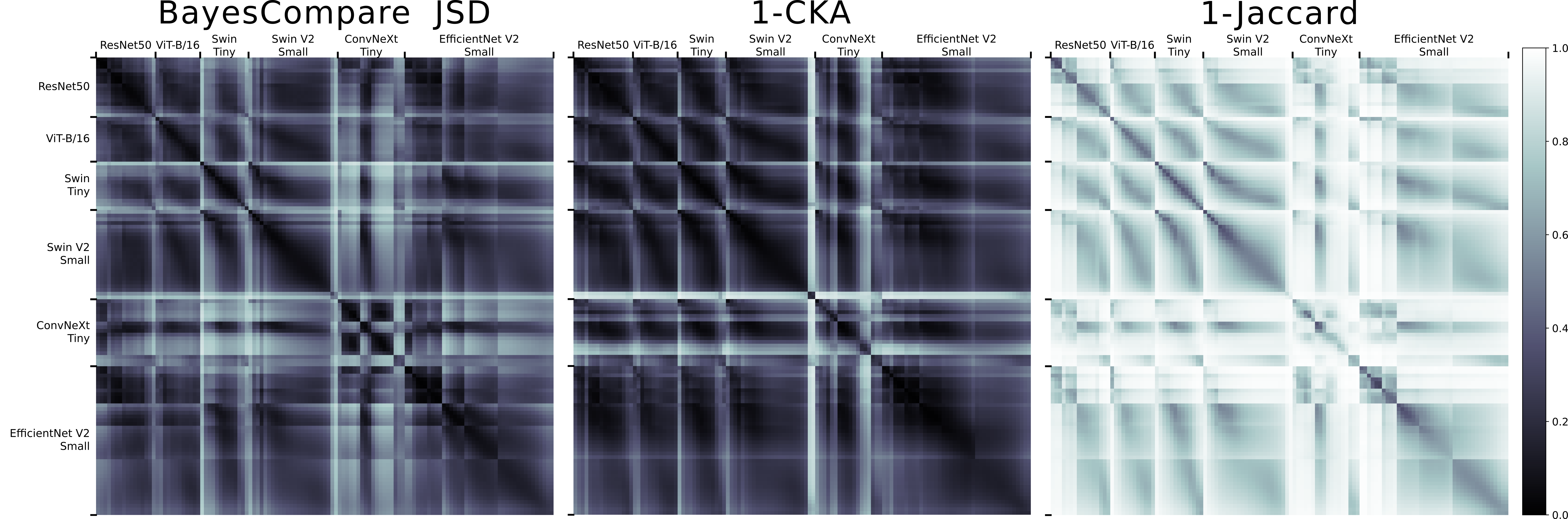}}
  \caption{Averaged distance matrices for JSD (at $b=0.01$), CKA and Jaccard over 5 model instances for all models, based on the 1000 images used in Experiment 1.}
  \label{fig:heatmaps}
\end{figure}

\section{Evaluations and Results}
\label{sec:evaluations_and_results}

\subsection{Experimental Setup}

In our experiments, we consider six widely used neural network architectures for image classification: ResNet-50 \cite{resnet}, Vision Transformer (ViT-B/16) \cite{vit}, Swin Transformer Tiny \cite{swint}, Swin Transformer V2 Small \cite{swin_v2}, ConvNeXt Tiny \cite{convnext} and EfficientNet V2 Small \cite{efficientnetv2}. We train 4 instances of each network on ImageNet-1k \cite{ILSVRC15} with minor modifications in their base training recipes, such as different image augmentation policies or learning rates, in addition to different random initializations (see Table \ref{tab:models_and_trainings} in Appendix~\ref{sec:models_and_training} for details). An additional instance for each architecture is a pretrained model sourced from TorchVision (BSD-3-Clause License) \cite{torchvision2016}. Validation performance of the different instances is similar.

We compute distance matrices, which contain selected layers of all instances of all the models (see Appendix~\ref{sec:distance_matrices}), using BayesCompare and existing methods. For all experiments, we use randomly chosen unlabeled images from MS COCO (CC BY 4.0) \cite{lin2014microsoft} (unlabeled2017) as inputs for obtaining representations.

\paragraph{Comparison Methods}
We compare our methods against the following methods: \emph{RSA} with an Euclidean distance RDM compared with a Spearman rank correlation; \emph{Normalized Bures Similarity}, which is equivalent to orthogonal Procrustes analysis; linear \emph{Centered Kernel Alignment} and its unbiased counterpart, \textit{unbiased CKA}; \emph{distance correlation} of Euclidean distances; \emph{Jaccard} similarity, which performed best in recent vision benchmarks \cite{klabunde2025resi}; and a kernel-based implementation of \emph{GULP}.  We restrict ourselves to metrics that can be computed from kernel or distance matrices. This excludes primarily the CCA-based methods, which are already known to perform poorly in DNN comparisons \cite{kornblith2019similarity, klabunde2025resi} and the SoftMatching distance, which struggles with the high dimensionality of intermediate layer representations anyway. For methods that compute a similarity score, we evaluate  1 - similarity scores rather than the similarity scores themselves. 

Figure \ref{fig:heatmaps} shows the distance matrices for JSD in BayesCompare, CKA and Jaccard as examples, where the distances are averaged over the 5 instances for each architecture. It is evident that BayesCompare produces sensible results. In particular, both JSD and CKA show high similarities (equivalently small distances) for the self-similarity of models and a smooth decrease in similarity towards more distant layers. Also, both methods find some correspondences between architectures. However, as an example, the two metrics evaluate ConvNeXt representations differently. While BayesCompre finds most ConvNeXt layers to be highly distinct from all other architectures, CKA finds similarities for most ConvNeXt layers and other architectures. This result demonstrates that BayesCompare is substantially different from CKA. Jaccard, on the other hand, diverges from both metrics and finds much higher distances even between the corresponding layers of other instances (the diagonal). 

For consistency, we report the results in the main text figures with noise level $\sigma_{\epsilon} = 0.98$ ($b=0.05$) for the BayesCompare metrics, unless stated otherwise. In the summary table, Tab. \ref{tab:summary_results}, we report the best results of BayesCompare and indicate the noise level that yields it. Experimental results of other noise levels are shown in the corresponding Appendix section of that experiment. In Appendix~\ref{sec:rep_similarity_meas}, we provide definitions of all metrics, as well as the hyperparameters used.

\subsection{Experiment 1: \textit{Layer Retrieval}} 
Corresponding layers should be very similar across instances of the same network that differ only in slight changes in their training recipes (e.g., different initialization or augmentation policies). In particular, all other layers should be less similar, so that choosing the most similar layer retrieves the corresponding layer. We call the extent to which this is true the \emph{layer retrieval ability} of a metric.

\paragraph{Evaluation Method.} We quantify layer retrieval ability using the silhouette score (SS) \cite{thobani2024inter, rousseeuw1987silhouettes}. The silhouette score measures how well a class is clustered compared to the distance to other classes. It ranges from -1 to 1, with higher values indicating better clustering. Here, one class is the corresponding layers from the 5 instances of the same architecture, while the other class is all the other layers, including those of the same architecture.

The amount of additive noise on the covariance matrices determines the scale of the distances (see Section \ref{sec:bayescompare_framework}). Therefore, in this experiment, we sweep a wide range of values for the noise level parameter in Eq. \ref{eq:pred_dist_w_b}: $b=[0.05, 0.02, 0.01, 0.005, 0.002]$. Since we use a randomly chosen 1000-image set to obtain representations in this experiment ($n=1000$), these $b$ values correspond to the noise variance values $\sigma_{\epsilon}^2 = [0.98, 0.95, 0.91, 0.83, 0.67]$, respectively. 

\begin{figure}
\begin{center}
    \includegraphics[width=\columnwidth]{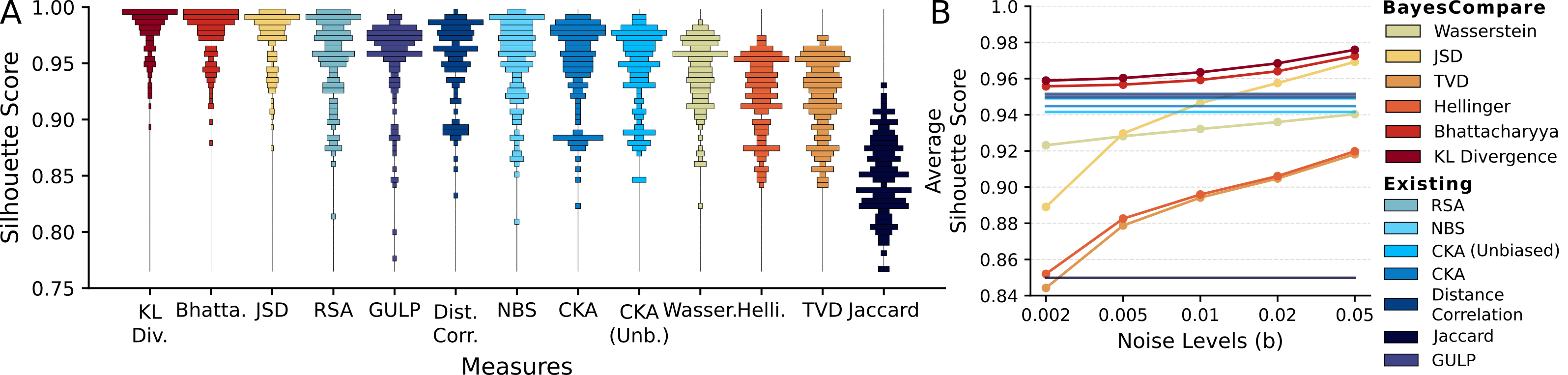}
  \end{center}
  \caption{\textit{Layer retrieval performance of metrics:} A: Silhouette score histogram for each measure aggregated over all models, shown for noise level $\sigma_{\epsilon} = 0.98$ ($b=0.05$), each datapoint corresponds to a DNN layer, B: Average silhouette score over layers and models per noise level.}
  \label{fig:exp1_ss_results}
\end{figure}

\paragraph{Results.} All tested metrics are able to discriminate corresponding layers from the other layers decently, evidenced by all silhouette scores being greater than or equal to 0.75, see Figure \ref{fig:exp1_ss_results}~A. However, KL divergence, Bhattacharyya and JSD measures yield particularly high scores, showing that BayesCompare can improve layer retrieval over existing methods. We confirm these results with statistical tests on different image subsets and find these differences between metrics are significant, as shown in Appendix~\ref{sec:statistics_on_exp1}.

To observe the effects of noise level on the discrimination performance of BayesCompare metrics, we compute the average of the silhouette score over all layers and models, per noise level (Fig. \ref{fig:exp1_ss_results}~B). Although KL divergence and Bhattacharyya show a slight decrease in the average silhouette score as the noise level decreases, they remain the best discriminating metrics. The average silhouette score decrease is more evident for JSD, TVD and Hellinger. This is because these metrics are bounded by 1. As noise decreases, self-distances start to grow while the distances to other layers cannot increase further, which decreases the silhouette score (see the effects of noise variance on the JSD distance matrix in the Appendix~\ref{sec:distance_matrices} Fig.~\ref{fig:noise_effects}).

\subsection{Experiment 2: \textit{Preservation of Layer Monotonicity}}

As layers in a neural network perform sequential operations, their representations typically change gradually, resulting in higher similarity between neighboring layers. Conversely, the similarity between layers decreases as the distance between them increases \cite{klabunde2025resi}. This phenomenon is called layer monotonicity, and an effective metric should accurately capture this gradual change. The same 1000-image random set as in Experiment 1 is used for this experiment.

\begin{wrapfigure}[14]{r}{0.6\textwidth}
\vspace{-7mm}
  \centering
    \includegraphics[width=0.6\columnwidth]{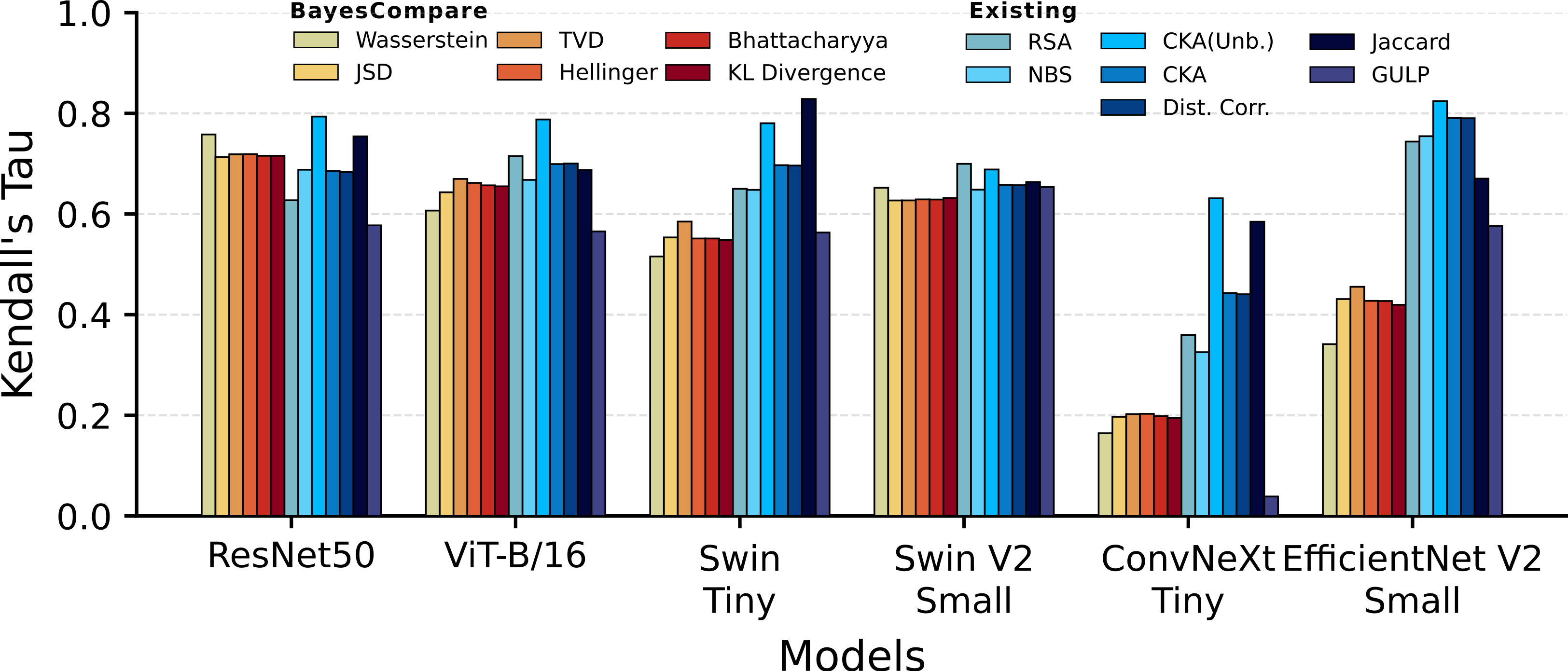}
  \caption{\textit{Preservation of layer monotonicity:} Kendall's Tau-b is used to measure how much each metric preserves the gradual change in representational similarity between neighboring layers in the network.}
  \label{fig:exp2_layer_monotonicity_results}
\vspace{3mm}
\end{wrapfigure}

\paragraph{Evaluation Method.}  To measure the preservation of layer monotonicity, we compute Kendall's $\tau$ coefficient \cite{kendall1938new} between the distance of two layers in the network and their distance according to the different representational similarity measures. A value of $\tau = 1$ indicates perfect alignment between the vectors. For the physical distance between two layers in the network, we create a Toeplitz matrix of the same shape as the distance matrix, where the elements are pairwise absolute index differences. For the representational distance matrix, we use the self-similarity matrix of an architecture averaged over its instances. Then, we compute the $\tau_b$ statistic between the representational distance matrix and the physical distance matrix, per model architecture. 

\paragraph{Results.} Layer monotonicity varies strongly with the model architecture, and ConvNeXt has the lowest layer monotonicity score among all networks, for all metrics, as shown in Fig. \ref{fig:exp2_layer_monotonicity_results} (see App. \ref{sec:layer_monotonicty_appendix} for other noise levels). All distances within BayesCompare yield very similar results, matching existing methods as well, which sometimes score slightly higher and sometimes slightly lower. The only exception is GULP, which almost always scores worse. Overall, we can say that most metrics preserve the gradual representational change across layers for most networks.

\subsection{Experiment 3: \textit{Consistency across Image Sets and Sizes}} 

For results obtained with an image set to be generalizable to the population of all images, different random image sets should yield similar comparison results, ideally with as few images as possible. Furthermore, the number of images used should not systematically change results. To test these aspects, we compute representational similarities between the models using 100 randomly sampled MS COCO subsets per set size ($n = [50, 100, 200, 500, 1000]$), totaling 500 image sets and compare results between samples.

\paragraph{Evaluation Method.} To assess consistency independent of the metric's scale, we use the intraclass correlation coefficient (ICC) \cite{icc_source_paper, icc_implementation} for comparisons of distances between image sets. We also investigate how the mean and variance of the distances change with the number of images. For this, we compute the mean and variance for each element in the distance matrix over the random sets, for each set size. Then, we report the average of the mean and variance over the elements. Ideally, the mean should remain constant, while the variance should decrease as more images are used for computations.

\begin{wrapfigure}[19]{r}{0.5\textwidth}
  \vspace{-9mm}
  \centering
    \includegraphics[width=0.5\columnwidth]{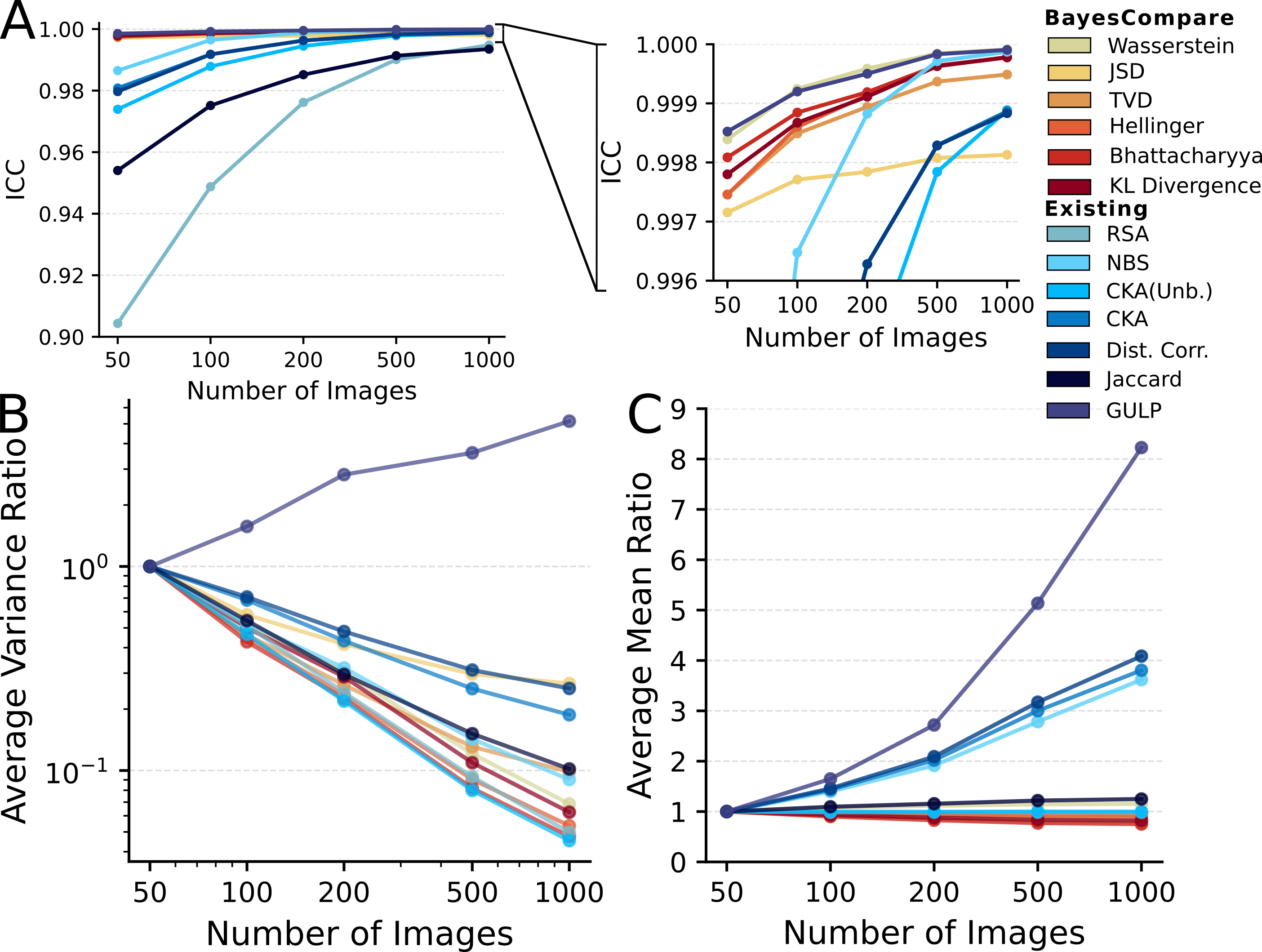}
  \caption{\textit{Consistency across image sets and sizes:} A: ICC scores as a measure of consistency across random sets of different sizes, B: Average variance of distances for different set sizes divided by the variance at $n=50$, C: Average mean distance for different set sizes divided by the mean for $n=50$.}
  \label{fig:exp3_consistency_results}
\end{wrapfigure}

\paragraph{Results.} As expected, for all metrics, the consistency of distances increases with increasing number of images, as shown in Figure \ref{fig:exp3_consistency_results}~A. Nevertheless, the effect of the number of images on different metrics differs in severity. All BayesCompare metrics yield highly reliable results even with a set size of $n=50$, with only JSD slightly less consistent, perhaps due to sampling errors in the computation \footnote{JSD and TVD do not have a closed-form solution for Gaussian distributions. These distances are computed numerically, by sampling.}. GULP also shows highly consistent results throughout. CKA and Distance correlation perform considerably worse but stabilize for sets of 500 or 1000 images. Interestingly, unbiased CKA performs slightly worse than CKA, for almost all of the set sizes. Finally, Jaccard and RSA yield substantially less consistent results.

For most metrics, the mean distance changes little with the number of images, within $\pm 10\%$ of the value at 50 images, see Figure \ref{fig:exp3_consistency_results}~C. However, GULP's average distance increases substantially with sample size. Similarly, the mean distance of distance correlation, both CKA versions and NBS increases, although not as high as GULP. Among the subtly changing metrics, Jaccard and Wasserstein show a slight increase in mean with increasing sample size, while all other BayesCompare metrics show a small decrease in their mean. Unbiased CKA shows the smallest change across sample sizes.

All metrics, except GULP, show the expected behavior: the variance decreases with a larger sample size, as illustrated in Figure \ref{fig:exp3_consistency_results}~B. The variance change with respect to $n=50$ was at least 25\% at $n=1000$ for all other metrics. CKA, distance correlation and JSD showed the smallest change; Bhattacharyya, Hellinger and unbiased CKA showed the greatest change, relatively. 

\subsection{Experiment 4: \textit{Grounding Representational Similarity with Functional Similarity}} 

Representations can be useful for downstream tasks as input proxies. Following this idea, a natural way to ground representational similarity is to compare it with the functional similarity of layers. Accordingly, a good representational similarity measure should correlate with the linearly decodable information in the layer representations.

\paragraph{Evaluation Method.}First, we train linear probes using representations of each layer obtained with an OOD dataset consisting of bird images, the CUB-200-2011 dataset \cite{wah2011caltech}. Then, we obtain the test set predictions of linear probes for each layer and we compute Cohen's Kappa between these predictions to measure the functional similarity between layers. Lastly, we compute the Spearman's Rho rank correlation between the functional similarities and the representational similarities (see Appendix  \ref{sec:funct_analysis} for the details).

\begin{wrapfigure}[12]{r}{0.6\textwidth}
\vspace{-11mm}
  \centering
    \includegraphics[width=0.6\columnwidth]{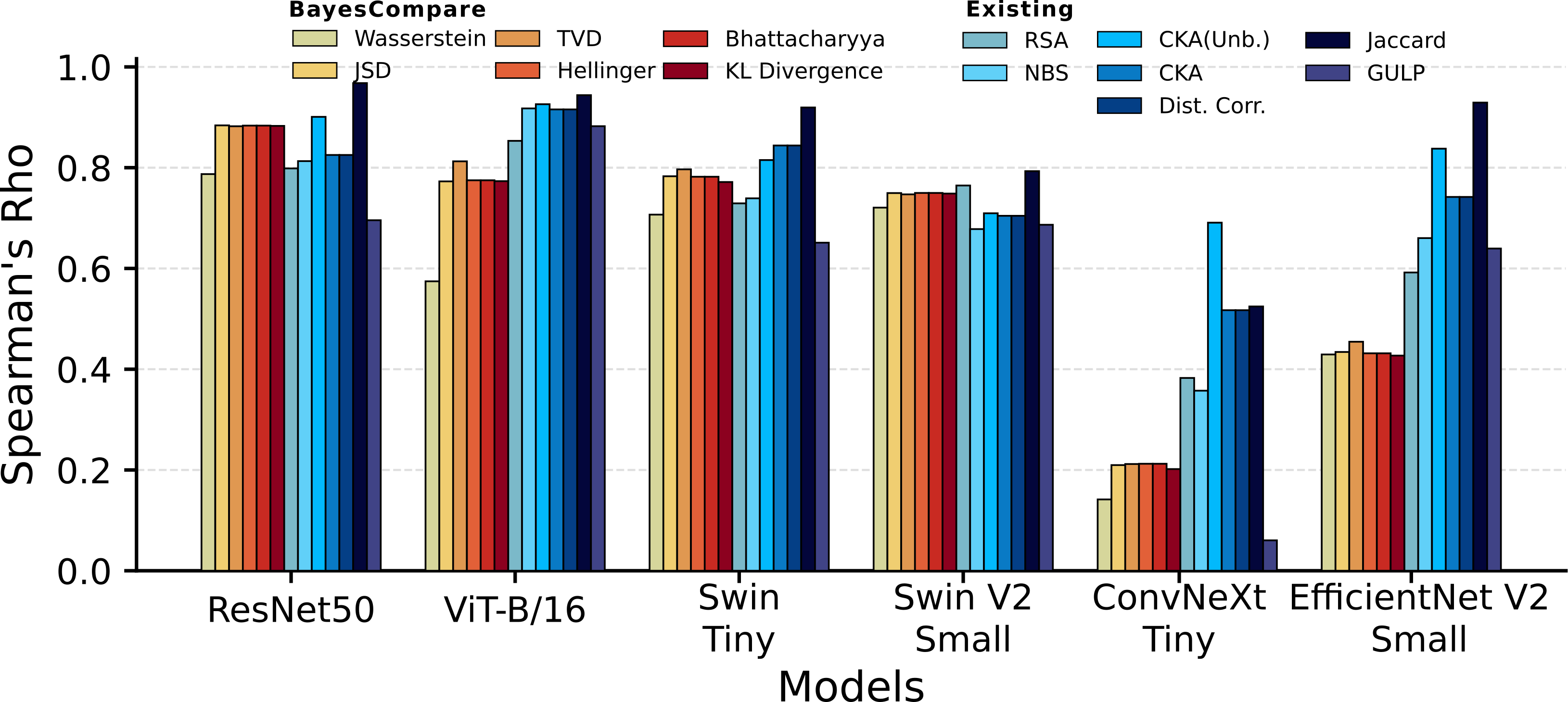}
  \caption{\textit{Grounding representational similarity with functional similarity:} Rank correlation, Spearman's $\rho$, between functional and representational similarity.}
  \label{fig:functional_sim_results}
\end{wrapfigure}

\paragraph{Results.} The correspondence between representational and functional similarity varies substantially across models for each metric, and using different datasets to compute representations yields even higher variance in metrics' performance (See App. \ref{sec:funct_analysis}). The Jaccard metric consistently demonstrates the best performance, confirming earlier findings in \cite{klabunde2025resi}, whereas GULP performs worst among the metrics evaluated. BayesCompare metrics score similarly well as existing methods, with the order depending on the model and dataset used for evaluation.

\subsection{Effects of Rank Transformation}
\label{sec:effects_of_rank_transformation}

To diminish the effects of scale and boundedness, we apply a rank transformation to the distance matrices before subjecting them to our experiments. In this way, we could compare only the rank order that the metrics assign to each distance. 

\begin{wrapfigure}[18]{r}{0.5\textwidth}
\vspace{-12mm}
\begin{center}
    \includegraphics[width=0.5\columnwidth]{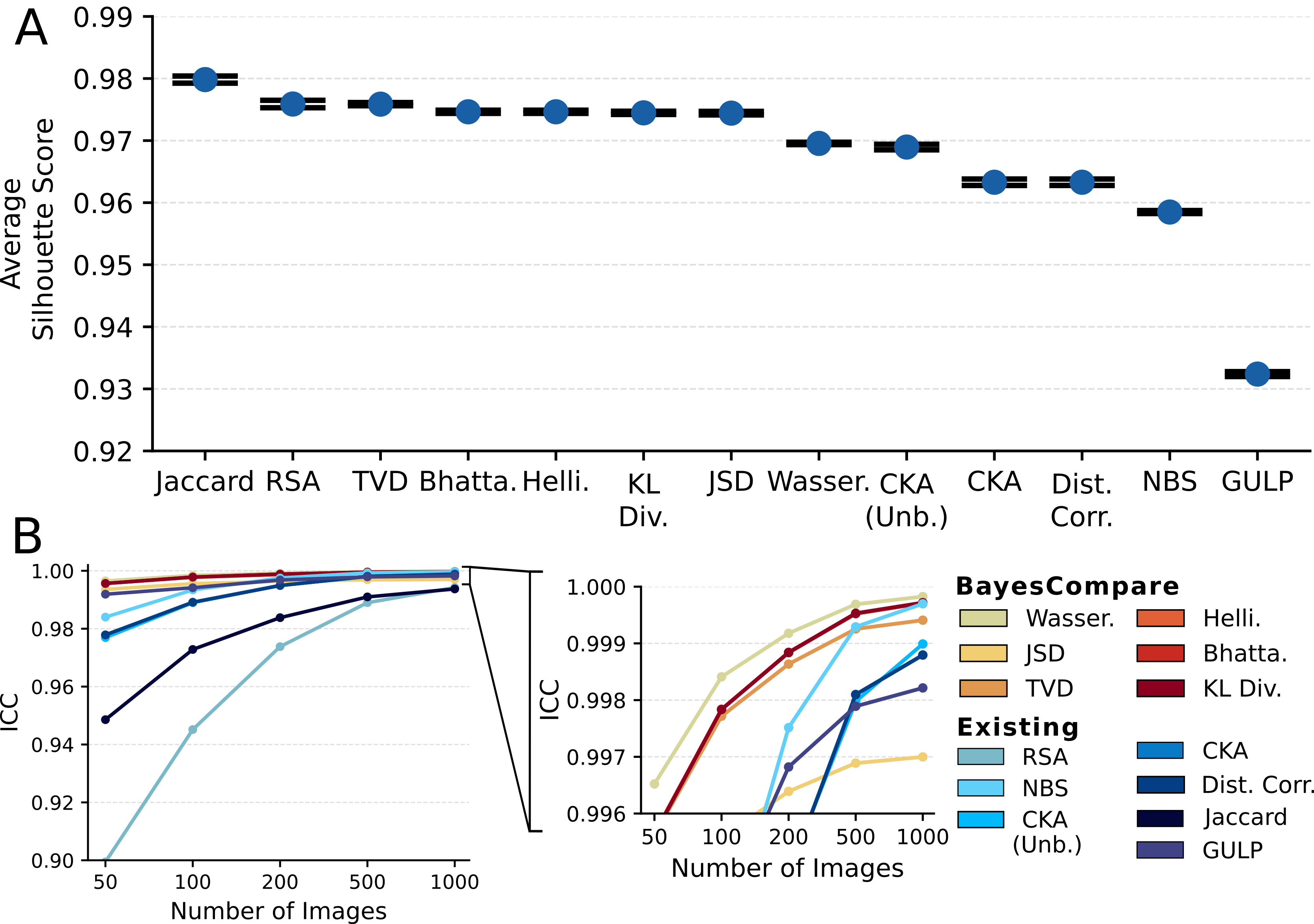}
  \end{center}
  \caption{Results after rank transformation. A) Mean silhouette scores over 100 random image sets, with $n=1000$ after rank transformation, error bars show the standard deviation, and B) the ICC scores after rank transformation.}
  \label{fig:ranked_results}
\end{wrapfigure}

First, we evaluate the silhouette score for layer retrieval after rank transformation. The average silhouette scores of all metrics increase to more than 0.93, and the differences between metrics get smaller. To identify whether this small difference was meaningful, we computed average silhouette scores from the rank-transformed distance matrices of Experiment 3, per metric and randomized image set, using only the matrices with $n=1000$. Then, we use the Wilcoxon signed-rank test to compare pairwise differences between the metrics' average silhouette scores. The pairwise differences among BayesCompare’s Hellinger and Bhattacharyya metrics are not significant. Additionally, TVD and RSA do not differ significantly, nor do CKA and distance correlation. All other metric pairs differ significantly ($p < 0.05$, Bonferroni corrected). These results show that Jaccard has the highest silhouette scores after rank transformation, closely followed by TVD and RSA. GULP performed the worst in terms of average silhouette scores after rank transformation.

Second, we repeat the ICC computation of Experiment 3 with rank-transformed distance matrices. Wasserstein performs the best for all set sizes, coming just ahead of Bhattacharyya, KL divergence and TVD. All BayesCompare metrics score higher than existing metrics. JSD does not perform as well as other BayesCompare metrics for $n\geq200$, probably due to numerical approximation errors becoming relevant. Among the existing metrics, NBS performs best, catching up with BayesCompare at $n=500$ or $n=1000$. All other existing methods remain lower than the BayesCompare methods, except for JSD. Jaccard and RSA still show noticeably poorer consistency after rank transform.

\subsection{Relations between Metrics}
\label{sec:relations_bw_metrics}
The high similarities in performance of metrics after rank transformation prompt us to investigate the (dis)agreement between metrics. To understand the relationship between metrics, we compute the rank correlation coefficient (Spearman's $\rho_a$) between each pair of metrics, using the distance matrices obtained for Experiment 1.

\begin{wrapfigure}[17]{r}{0.5\textwidth}
\vspace{-5mm}
  \centering
    \includegraphics[width=0.5\columnwidth]{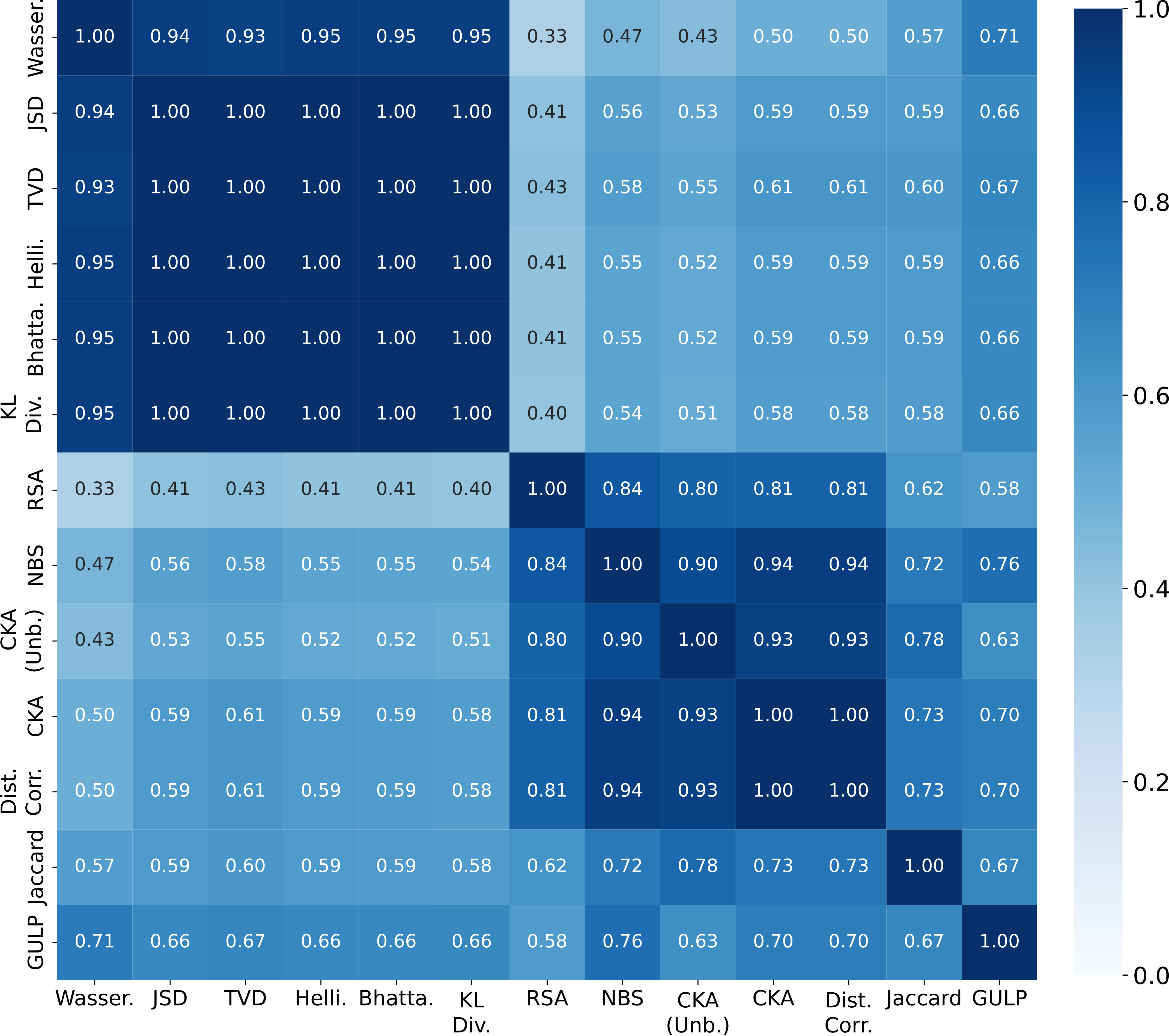}
  \caption{Rank correlation, Spearman's $\rho_a$, between metrics. Computed using the distance matrices of Experiment 1.}
  \vspace{12mm}
  \label{fig:metric_similarities}
\end{wrapfigure}

The rank correlation coefficients show that BayesCompare metrics yield highly similar results after rank transformation, as shown in Figure \ref{fig:metric_similarities}. Only Wasserstein gives slightly different results ($\rho_a \geq 0.93$). Among the existing metrics, we found that RSA is the most different from BayesCompare metrics, followed by unbiased CKA. Meanwhile, GULP is the most similar metric to the BayesCompare metrics. This result shows that BayesCompare metrics capture a different aspect of representational similarity from existing methods.

Among the existing methods, distance correlation and CKA turned out to be the same after rank transformation, indicating a non-linear relationship between these metrics. This finding is consistent with the known relation between these two metrics \cite{sejdinovic2013equivalence}. The similarities between the CKA-distance correlation pair, NBS and RSA are also high ($\rho_a \geq 0.81$). These high similarities between those four metrics confirm the established close relationships between them \cite{harvey2024duality, williams2024equivalence}. On the other hand, Jaccard and GULP show a separation from this group of metrics.

These results are consistent with the findings in Section \ref{sec:effects_of_rank_transformation}, where we found no significant differences between some of the metric pairs in terms of the average silhouette scores after rank transformation. The finding here that CKA and distance correlation are the same, up to a non-linear transform, explains the results in the previous section. Similarly, the finding of $\rho_a = 1$ between Bhattacharyya and Hellinger is consistent with the fact that they are related by a non-linear transform; see Appendix \ref{sec:distances}. Table \ref{tab:summary_results} summarizes the results of all experiments.

\section{Discussion}
\label{sec:discussion}

We establish BayesCompare as an effective way of measuring representational similarity. Comparing the prior predictive distributions for linear readouts from DNN representations yields well-interpretable and quick-to-compute metrics. BayesCompare performs better than all other tested methods at layer retrieval, yields highly stable results across random image choices --- even with small set sizes --- matches the order of layers well, and correlates with the functional similarity of layers, as we confirm in extensive experiments with various ImageNet-trained networks.

Two of the other comparison methods stand out: Jaccard and unbiased CKA. Jaccard yields a higher silhouette score after rank transformation and correlates more strongly with functional similarity. These effects strongly rely on the use of a rank transform, because Jaccard distance considers layers to be quite different from themselves across instances and thus yields very bad silhouette scores without the rank transform. Also, Jaccard distance estimates are quite variable across image samples and Jaccard distance is not differentiable as it relies on a hard neighborhood classification. Thus, the range of practical situations for which Jaccard distance is preferable is quite limited.

Unbiased CKA shines particularly in similarity to distance in the network (Exp 2) and functional similarity (Exp 4) and, in contrast to Jaccard, is differentiable. Also, it achieves the smallest mean change and the strongest reduction in variance with the number of images used, although the differences in these metrics are small. It is not particularly consistent across image sets and sizes and its performance for layer retrieval is mediocre, too.  Thus, the choice between unbiased CKA and our new BayesCompare methods is a real trade-off: If one aims to achieve the best alignment with functional measures for a differentiable measure, unbiased CKA works better, but if one aims for differentiating models and layers as effectively and consistently as possible, BayesCompare is the better choice.

None of the other methods has a clear advantage over BayesCompare in any experiment and each has some disadvantage: RSA yields comparable silhouette scores, but substantially higher variance of results across image samples. NBS, CKA, and distance correlation yield slightly worse results across the board. Finally, GULP yields inadequate layer recovery after rank transform, increasing values with higher variance if more images are used for evaluation, impairing its interpretability, and relatively low correlations with functional similarity. Thus, BayesCompare seems like a good general-purpose solution. Overall, the outcomes of our four experiments are consistent with \cite{klabunde2025resi}: no single metric performs best across all tasks; different metrics succeed for different purposes.

BayesCompare performs decently well across all evaluations, with really good results for stability across image samples and layer retrieval. Additionally, BayesCompare yields differentiable, proper metrics in the space of representations that are highly stable across image samples. These properties should make BayesCompare particularly well suited for optimizing distances between representations (e.g. stimulus optimizations for explainable AI or teacher-student setups for network training). These application cases make the BayesCompare metrics clearly practically relevant

Rank transforming distances before running evaluations turned out to be quite informative, even though rank transforming distances is rarely useful for applications, where we typically want our distances to be continuous values that are independent of the other representations we compare to and ideally form a proper metric. Without the rank transformation, final non-linearities on the distances have strong effects on performance metrics. For example, Hellinger and Bhattacharyya distances yield substantially different results, while they can be transformed into each other exactly. Also, computing rank correlations to investigate the relations between metrics revealed the high similarities among BayesCompare methods and the non-linear relationship between CKA and distance correlation.

Our evaluations also provide guidance on which BayesCompare variants to use: If the results need not be a proper metric, we recommend the symmetrized KL Divergence or Bhattacharyya measures. If a proper metric is necessary, we recommend JSD with $b=0.01$.

\textit{Metric selection} is mostly informed by Exp. 1, where BayesCompare's KL Divergence and Bhattacharyya measures performed best among all metrics, independent of noise level. Among the true distance metrics, BayesCompare's JSD with an intermediate noise level ($b=0.01$ corresponding to $\sigma_{\epsilon}^2 = 0.91$ for 1000 images) performed best, leading to our recommendation. In all other experiments, the different metrics perform similarly well. The only metric to avoid is the Wasserstein distance, which performs noticeably worse.

While the \textit{noise level} can have slight task-dependent effects, it does not change the qualitative results of the experiments. In Exp. 1, the top-performing metrics remain superior regardless of noise level. In Exp. 2 (layer monotonicity), the ability of all BayesCompare metrics to capture monotonicity improves with smaller noise levels. For Exp. 3, we tested two noise levels $b=0.05$ and $b=0.01$ and the results remain categorically similar, with BayesCompare metrics yielding the most stable outcomes regardless of noise level. Thus, the range of noise levels we considered appears to be acceptable overall. We recommend a high noise level for KL divergence and Bhattacharyya to realize the slight advantage in Exp. 2 and recommend an intermediate noise level for JSD to prevent saturation effects (see Appendix Fig. 9).

To support future applications of the BayesCompare methods, we release a Python package (MIT License) that efficiently computes our methods for neural network representations, implemented in PyTorch.

\input{tables/summary_table}

\paragraph{Limitations.}
Although we use a diverse set of vision network architectures, we consider only models trained with supervised learning for an object classification task. Furthermore, we used a set of selected layers from the architectures to construct a reasonably sized distance matrix. BayesCompare can be used in any setup where a linear probe can be used on the internal representations. Therefore, we expect these results to generalize to networks trained for different tasks, using different training methods, and with different layers, but this remains untested. 

\paragraph{Future Directions.} 
For establishing BayesCompare as a representational similarity metric, we kept the prior for our weights as a simple zero-mean Gaussian. A potential avenue for future work is to investigate the use of alternative priors for the weights and exploration of different readout functions. With BayesCompare, it is possible to perform a wide range of layer-specific analyses of networks, a topic that was rather overlooked in the literature. A direction for future work is to investigate commonalities between similar layer types in different architectures and assess the performance of representations in terms of predicting the biological neural activations.

\begin{ack}
This project is supported by the Luxembourg National Research Fund (FNR) C24/IS/18854622/BayesCompare. The simulations were performed on the Luxembourg national supercomputer MeluXina and the High Performance Computing facilities of the University of Luxembourg (UL HPC) ~\citep{VCPKVO_HPCCT22} {\small -- see \url{https://hpc.uni.lu}}. The authors gratefully acknowledge the LuxProvide and UL HPC teams for their expert support.
\end{ack}

{\small
\bibliographystyle{IEEEtran}
\bibliography{refs}
}


\appendix

\section{Appendices}

\input{appendix/existing_method_implementations}

\input{appendix/distances_and_divergences}

\input{appendix/equivalence_classes}

\input{appendix/experiment_resources}

\input{appendix/models_and_trainings}

\clearpage
\input{appendix/distance_matrices}

\clearpage
\input{appendix/experiment1}

\clearpage
\input{appendix/experiment2}

\clearpage
\input{appendix/experiment3}

\clearpage
\input{appendix/experiment4}


\end{document}

%% file: tables/summary_table.tex
\begin{table*}[!ht]
    \caption{Summary of experimental results and evaluations. `r.t.' stands for rank transformation. For Experiment 3, mean change and variance change are reported for $n=1000$ with respect to $n=50$ in terms of percent change. The last row shows the best noise levels for BayesCompare metrics for each experiment.}
    \label{tab:summary_results}
\centering
\resizebox{\linewidth}{!}{
\rowcolors{3}{white}{Gray}
\begin{tabular}{lcccccccl}
\toprule
\multirow{2}{*}{Metric} & EXP1 & EXP1 & EXP2 & EXP3 & EXP3 & EXP3 & EXP3   &EXP4\\
 & (avg. SS) & (avg. SS - after r.t.) & (avg. $\tau$) & (avg. ICC) & (change of mean \%) & (var. change \%) & (avg. ICC - after r.t.)   &(avg. $\rho$)\\
\midrule
Wasserstein       & .9403 & .9725 & .5606 & \textbf{.9994} & 59.6& -87.0& \textbf{.9987} &.6084\\
JSD               & .9693 & .9764 & .6084 & .9987 & 3.3& -82.2& .9977 &.6992\\
TVD               & .9182 & .9769 & .6088 & .9988 &7.5& -92.3& .9983 &.6989\\
Hellinger         & .9198 & .9763 & .6095 & .9990 & 6.4& -95.0& .9984 &.6975\\
Bhattacharyya     & .9726 & .9763 & .6078 & .9994 & -25.4& -95.0& .9984 &.6975\\
KL Divergence     & \textbf{.9759} & .9761 & .6107 & .9993 & -2.8& -92.3& .9984 &.6954\\
\midrule
RSA               & .9518 & .9759 & .6327 & \textcolor{red}{.9628} & -1.4& -95.0& \textcolor{red}{.9603}&.6867\\
NBS               & .9487 & .9587 & .6221 & .9963 & 261.8& -91.1& .9948 &.6943\\
CKA (Unbiased)    & .9416 & .9689 & \textbf{.7510}& .9906 & \textbf{-0.3}& \textbf{-95.3}& .9916 & .8134\\
CKA               & .9448 & .9634 & .6621 & .9932 & 28.5& -81.2& .9918 &.7581\\
Distance Correlation & .9497 & .9634 & .6614 & .9930 & 308.7& -74.7& .9918 &.7581\\
Jaccard           & \textcolor{red}{.8498} & \textbf{.9796} & .6982 & .9798 & 24.9& -89.7& .9780 &\textbf{.8464}\\
GULP              & .9510 & \textcolor{red}{.9323} & \textcolor{red}{.4957} & \textbf{.9994} & \textcolor{red}{722.8}& \textcolor{red}{400.9}& .9958 &\textcolor{red}{.5825}\\
\bottomrule
Best Noise Levels &  $b=0.05$ & 
 $b=0.02$ &  $b=0.002$ &  $b=0.01$ &  $b=0.01$ &  $b=0.01$ &  $b=0.01$ &  $b=0.01$ \\
\end{tabular}
}
\end{table*}

%% file: appendix/existing_method_implementations.tex
\subsection{Representational Similarity Measures}
\label{sec:rep_similarity_meas}

The activities of a DNN layer with $k$ neurons for a list of $n$ stimuli are formed into a matrix $\X \in \mathbb{R}^{n \times k}$. Then, the kernel matrix for this layer and the stimulus set is defined as $\mathbf{K_x} = \cov$. Based on this, the double-centered kernel matrix is:

\begin{equation}
\label{eq:K_dc}
    \Kxdc= \mathbf{C}\cov \mathbf{C}, \quad \text{where} \quad \mathbf{C}=\mathbf{I}_n - \frac{1}{n} \mathbf{1}\mathbf{1}^T.
\end{equation}

Here, $\mathbf{I}_{n}$ is the $n \times n$ identity matrix and $\mathbf{1}\mathbf{1}^T$ is an $n \times n$ matrix of ones. 

The following sections are the implementations of representational similarity measures between two hypothetical layers $l_x$ and $l_y$. The kernel matrices for layer $l_x$ are defined above. Similarly, for the layer $l_y$ with $m$ neurons and for the same list of stimuli $n$, the activation matrix is  $\Y \in \mathbb{R}^{n \times m}$ and the kernel matrix is $\mathbf{K_y} = \Y \Y^T$. The double-centered kernel matrix for layer $l_y$ follows the same relations shown in Eq. \ref{eq:K_dc} and will be denoted as $\Kydc$.

\paragraph{Representational Similarity Analysis (RSA).} \cite{kriegeskorte2008representational} We used RSA with Euclidean distance for inner similarity and Spearman's rank correlation for outer similarity. First, the squared Euclidean distance matrix from each kernel matrix is obtained with the following relation, shown only for $\Kx$:

\begin{equation}
    \mathbf{D_x}^2_{ij} = \Kx_{ii} + \Kx_{jj} - 2\Kx_{ij}
\end{equation}

The upper-triangular entries of the Euclidean distance matrix are rank-transformed and put into vectors $\mathbf{d_x}$ and $\mathbf{d_y}$,

\begin{equation}
    \mathbf{d_x}  = \mathrm{rank}\left[(\mathbf{D_x}_{ij})_{i<j}\right], \quad \mathbf{d_y}  = \mathrm{rank}\left[(\mathbf{D_y}_{ij})_{i<j}\right]
\end{equation}

Then, Spearman's rank correlation ($\rho_a$) is computed between the Euclidean distance vectors, with the following:

\begin{equation}
     \rho_a(\mathbf{d_x}, \mathbf{d_y}) = \frac{12\mathbf{\Tilde{d}_x}^T \mathbf{\Tilde{d}_y}}{r^3 - r},
\end{equation}
where $\mathbf{\Tilde{d}_x} = \mathbf{d_x} - \frac{1}{r}\sum_{i=0}^{r}i$ and $\mathbf{\Tilde{d}_y} = \mathbf{d_y} - \frac{1}{r}\sum_{i=0}^{r}i$ and $r$ is the dimension of the vectors.

\paragraph{Normalized Bures Similarity (NBS).} \cite{tang2020similarity} Normalized Bures Similarity is computed with the double-centered kernel matrices as follows, 

\begin{equation}
    s_{\mathrm{NBS}}(\Kxdc, \Kydc) = \frac{\tr \left[ \left( \Kxdc^{1/2} \Kydc \Kxdc^{1/2} \right)^{1/2}\right]}{\sqrt{\tr(\Kxdc)\tr(\Kydc)}}.
\end{equation}

For a more stable numerical computation, we implemented the following equivalent expression:
\begin{equation}
    s_{\mathrm{NBS}}(\Kxdc', \Kydc') = \tr\left[\left( (\Kxdc')^{1/2} \Kydc' (\Kxdc')^{1/2} \right)^{1/2} \right],
\end{equation}
where the kernel matrices are trace normalized beforehand: $\Kxdc' = \frac{\Kxdc}{\tr(\Kxdc)}$ and $\Kydc' = \frac{\Kydc}{\tr(\Kydc)}$.

\paragraph{Centered Kernel Alignment (CKA).} \cite{kornblith2019similarity} CKA computes the similarity between two double-centered kernel matrices as follows,

\begin{equation}
\label{eq:cka}
    s_{\mathrm{CKA}}(\Kxdc, \Kydc) = \frac{\tr(\Kxdc\Kydc)}{\sqrt{\tr(\Kxdc^2)\tr(\Kydc^2)}}.
\end{equation}

\paragraph{Unbiased Centered Kernel Alignment.} \cite{murphy2024correcting}\cite{szekely2014partial} The CKA definition above may cause high similarity values for uncorrelated Gram matrices with growing feature-sample ratios. This bias can be mitigated with an unbiased HSIC estimator: first set all diagonal entries of the Gram matrix to zero, then compute the double-centering and CKA. Formally, the unbiased and double-centered matrix is

\begin{equation}
    \mathbf{\Tilde{K}}_{\mathbf{x}ij}= \begin{cases}
    \Kx_{ij} - \frac{1}{n-2}\sum_{l=1}^{n} \Kx_{il} - \frac{1}{n-2}\sum_{m=1}^{n} \Kx_{mj} + \frac{1}{(n-1)(n-2)}\sum_{l,m=1}^{n} \Kx_{ml} & \text{if } i \neq j \\
    0 & \text{if } i = j \\
    \end{cases}
\end{equation}

Then, using $\mathbf{\Tilde{K}}_{\mathbf{x}}$ and $\mathbf{\Tilde{K}}_{\mathbf{y}}$, unbiased CKA is computed with the same equation in Eq. \ref{eq:cka}. 

\paragraph{Distance Correlation.} \cite{szekely_measuring_2007} Distance correlation is computed by:

\begin{equation}
    s_{\text{DistCorr}}(\Kxdc, \Kydc) = \frac{\dcov(\Kxdc, \Kydc)}{\sqrt{\dcov(\Kxdc, \Kxdc) \dcov(\Kydc, \Kydc)}},
\end{equation}

where the distance covariance is defined as,

\begin{equation}
    \dcov(\Kxdc, \Kydc) = \frac{1}{n^2} \sum_{i=1}^{n} \sum_{j=1}^{n} \mathbf{\Bar{K}}_{\mathbf{x}ij}\mathbf{\Bar{K}}_{\mathbf{y}ij}.
\end{equation}

Note that distance correlation computed with double-centered kernel matrices is equivalent to its computation with double-centered Euclidean distance matrices.

\paragraph{GULP.} \cite{boix2022gulp} For the GULP under kernel ridge regression, we followed the proof in \cite{boix2022gulp} that shows the equivalent expression for $d_{\lambda}(\X, \Y)$ in terms of kernel functions associated with $\X$ and $\Y$. 

\begin{align}
    d_{\lambda}(\mathbf{X}, \mathbf{Y})^2 = &\tr \left( (\Kx+\lambda \mathbf{I})^{-1} \Kx (\Kx + \lambda \mathbf{I})^{-1} \Kx \right) + \\ \nonumber
    &\tr \left( (\Ky+\lambda \mathbf{I})^{-1} \Ky (\Ky + \lambda \mathbf{I})^{-1} \Ky \right)\\ \nonumber
    &-2\tr \left( (\Kx+\lambda \mathbf{I})^{-1} \Kx (\Ky + \lambda \mathbf{I})^{-1} \Ky \right).
\end{align}

In our implementations, we set $\lambda = 0.01$.

\paragraph{Jaccard Similarity.} \cite{wang_towards_2020} Jaccard is a neighborhood-based measure. For each pair of elements in the activation matrix, it computes the ratio between the number of shared $k$ nearest neighbors (k-NN) (the intersection) and the total number of unique neighbors in both sets (the union). We used cosine similarity between elements for finding the k-NNs, obtained from the kernel matrices as follows,

\begin{equation}
    \mathbf{D_x}_{ij}^{\text{CosSim}} = \frac{\Kx_{ij}}{\sqrt{\Kx_{ii}\Kx_{jj}}}.
\end{equation}

Then, Jaccard is computed for a stimulus $i$, with the k-NNs of $\X$ and $\Y$, $\mathcal{N}_k^{\X}(i)$ and $\mathcal{N}_k^{\Y}(i)$, respectively.

\begin{equation}
    s_{\mathrm{Jaccard}}(\Kx, \Ky, i) = \frac{|\mathcal{N}_k^{\X}(i) \cap \mathcal{N}_k^{\Y}(i)|}{|\mathcal{N}_k^{\X}(i) \cup \mathcal{N}_k^{\Y}(i)|}.
\end{equation}

We set $k=10$, in our implementations.

%% file: appendix/distances_and_divergences.tex
\subsection{BayesCompare Framework}
\label{sec:bayescompare_measures}

To keep the notation consistent with the main text, we will denote the covariances of the prior predictive distributions for two hypothetical layers we are comparing as $\boldsymbol\Sigma_1$ and $\boldsymbol\Sigma_2$. For these layers, the activation matrices are $\X_1 \in \mathbb{R}^{n \times k}$ and $\X_2 \in \mathbb{R}^{n \times m}$. Substituting the corresponding Gram matrices, $\mathbf{K_1} = \X_1 \X_1^T$ and $\mathbf{K_2} = \X_2 \X_2^T$ into Eq. \ref{eq:pred_dist_w_b} gives,

\begin{equation}
\label{eq:restated_pred_dist_w_b}
    \boldsymbol\Sigma_1 = \frac{1}{1+bn}\frac{n\mathbf{K_1}}{\operatorname{tr} (\mathbf{K_1})} + \frac{bn}{1+bn} I \quad \text{and} \quad
    \boldsymbol\Sigma_2 = \frac{1}{1+bn}\frac{n\mathbf{K_2}}{\operatorname{tr} (\mathbf{K_2})} + \frac{bn}{1+bn} I.
\end{equation}

 In the following sections, we define divergences for general normal distributions with non-zero means and variances. However, in our implementations, we set the mean terms to zero and use the trace-normalized and noise-added covariance matrices indicated with $\boldsymbol\Sigma$ as defined in Eq.~\ref{eq:restated_pred_dist_w_b}.

\subsubsection{Distances}
\label{sec:distances}

\paragraph{Jensen-Shannon Distance.}

\citep{jsd_source_Sibson1969InformationR, JSD_endres_new_2003} Jensen-Shannon Divergence corresponds to mutual information between samples and their generating distribution labels. It is defined as \citep{jsd_source_Sibson1969InformationR},

\begin{equation}
\text{JSDiv}(P_1||P_2) = \frac{1}{2} D_{KL}(P_1||M)+\frac{1}{2} D_{KL}(P_2||M) \quad \text{where} \quad M = \frac{1}{2}(P_1+P_2).
\end{equation}

Here, $D_{KL}$ is the KL divergence. Explicitly writing the KL divergence expression gives us,

\begin{gather}
\text{JSDiv}(P_1||P_2) = \frac{1}{2} \int{p_1(x)\log_2{\frac{p_1(x)}{m(x)}}dx}+\frac{1}{2} \int{p_2(x)\log_2{\frac{p_2(x)}{m(x)}}dx},\\
\text{JSDiv}(P_1||P_2) = \frac{1}{2} \int{p_1(x)\log_2{\frac{2p_1(x)}{p_1(x)+p_2(x)}}dx}+\frac{1}{2} \int{p_2(x)\log_2{\frac{2p_2(x)}{p_1(x)+p_2(x)}}dx}.
\end{gather}

For all evaluations, the square root of the Jensen-Shannon Divergence is used, which is a metric and is called the Jensen-Shannon Distance \citep{JSD_endres_new_2003}. In this paper, we reserve the abbreviation JSD to refer to the Jensen-Shannon Distance. Therefore, JSD here is defined as,

\begin{equation}
    d_{\text{JSD}}(P_1,P_2) = \sqrt{JSDiv(P_1||P_2)}.
\end{equation}

Inserting the expression in Eq. 19 and taking the $\frac{1}{2}$ terms out gives us the following,
\begin{gather}
    d_{\text{JSD}}(P_1,P_2) = \sqrt{\frac{1}{2} \int{p_1(x)\log_2{\frac{2p_1(x)}{p_1(x)+p_2(x)}}dx}+\frac{1}{2} \int{p_2(x)\log_2{\frac{2p_2(x)}{p_1(x)+p_2(x)}}dx}},\\
    d^2_{\text{JSD}}(P_1,P_2) = \frac{1}{2} \int{p_1(x)\left[1 + \log_2{\frac{p_1(x)}{p_1(x)+p_2(x)}}\right]dx}+\frac{1}{2} \int{p_2(x)\left[1+\log_2{\frac{p_2(x)}{p_1(x)+p_2(x)}}\right]dx},\\
    d^2_{\text{JSD}}(P_1,P_2) = 1+ \frac{1}{2} \int{p_1(x)\log_2{\frac{p_1(x)}{p_1(x)+p_2(x)}}dx}+\frac{1}{2} \int{p_2(x)\log_2{\frac{p_2(x)}{p_1(x)+p_2(x)}}dx}.
\end{gather}

Then, the approximation used for estimating these integrals in the implementation is:
\begin{equation}
\label{eq:jsd_def}
        d^2_{\text{JSD}}(P_1,P_2) \approx \frac{1}{2K}\sum_{i=1}^K \log_2\frac{p_1(x_i^{(1)})}{p_1(x_i^{(1)}) + p_2(x_i^{(1)})} + \frac{1}{2K}\sum_{i=1}^K \log_2\frac{p_2(x_i^{(2)})}{p_1(x_i^{(2)}) + p_2(x_i^{(2)})} + 1,
\end{equation}
where $x_i^{(1)}$ and $x_i^{(2)}$ are samples of the two distributions. 

\paragraph{Total Variation Distance.} 

Total Variation Distance (TVD) is defined as the largest absolute difference between the probabilities that two distributions assign to any given event. The sampled estimation used in the implementation for BayesCompare is:
\begin{equation}
\label{eq:tvd_def}
    d_{\text{TVD}}(P_1,P_2) \approx \frac{1}{2K} \sum_{i=1}^K \max \left(0, 1 - \frac{p_2(x_i^{(1)})}{p_1(x_i^{(1)})}\right) + \frac{1}{2K} \sum_{i=1}^K \max\left(0, 1 - \frac{p_1(x_i^{(2)})}{p_2(x_i^{(2)})}\right).
\end{equation}

where $x_i^{(1)}$ and $x_i^{(2)}$ are samples of the two distributions. For both TVD and JSD, we set the sample size $K=10000$.

\paragraph{2-Wasserstein.}

\citep{wasserstein_source_kantorovich1960mathematical, peyre2019computational}The 2-Wasserstein distance measures the minimum cost required to transport one probability distribution into another. When computed between two multivariate Gaussians, $P_1 \sim \mathcal{N}(\mu_1,\Sigma_1)$ and $P_2 \sim \mathcal{N}(\mu_2,\Sigma_2)$, it has a closed-form solution as follows:
\begin{equation}
\label{eq:wass_def}
d_{\text{Wasserstein}}^2\left(P_1, P_2\right) = \| \boldsymbol\mu_1 - \boldsymbol\mu_2 \|_2^2 +   \operatorname{tr} \left( \boldsymbol\Sigma_1 + \boldsymbol\Sigma_2 - 2 \left( \boldsymbol\Sigma_1^{1/2} \boldsymbol\Sigma_2 \boldsymbol\Sigma_1^{1/2} \right)^{1/2}\right).
\end{equation}

It is known that the Bures distance and the 2-Wasserstein distance of zero-mean Gaussians are identical, simply because the formulae to compute them are \cite{acciaio2026geometry}. However, BayesCompare only trace-normalizes the Gram matrices, whereas methods we compare from the literature either double-center or transform to distances. Thus, the metrics cannot be computed from each other.

\paragraph{Hellinger (Jeffreys-Matusita).}

\citep{hellinger_source_hellinger1909neue,pardo2018} The Hellinger distance measures the Euclidean distance between the square-root representations of two probability distributions, $\sqrt{P_1}$ and $\sqrt{P_2}$. Its closed-form solution for two multivariate Gaussians is:

\begin{equation}
\label{eq:hellinger_def}
d_{\text{Hellinger}}^2\left(P_1, P_2\right) = 1 -
    \frac{ \left( \begin{vmatrix} \boldsymbol\Sigma_1 \end{vmatrix} \begin{vmatrix} \boldsymbol\Sigma_2 \end{vmatrix} \right)^{1/4} }{\begin{vmatrix} \frac{\boldsymbol\Sigma_1 + \boldsymbol\Sigma_2}{2} \end{vmatrix} ^{1/2} } \nonumber \exp{ \left( -\frac{1}{8} \left( \boldsymbol\mu_1 - \boldsymbol\mu_2 \right)^T\left( \frac{\boldsymbol\Sigma_1 + \boldsymbol\Sigma_2 }{2} \right)^{-1} \left( \boldsymbol\mu_1 - \boldsymbol\mu_2 \right) \right)}.
\end{equation}

It is directly related to the Bhattacharyya distance with the following non-linear relation:
\begin{equation}
    d_{\text{Hellinger}}^2\left(P_1, P_2\right) = 1 - \exp{(-d_{\text{Bhattacharyya}}\left(P_1, P_2\right))}.
\end{equation}

\subsubsection{Divergences}
\label{sec:divergences}
\paragraph{Kullback–Leibler Divergence.}

\citep{kullback1951information} The KL divergence quantifies how much one probability distribution differs from another by measuring the expected information lost when $P_1$ is used to approximate $P_2$. The KL divergence does not satisfy the symmetry and triangle inequality, therefore, it is not a proper metric. However, in this implementation, the following symmetrized KL divergence with the closed-form solution for Gaussians is used:

\begin{gather}
    d_{\text{KL}}\left(P_1, P_2\right) = \frac{1}{2} \ln{\frac{\begin{vmatrix} \boldsymbol\Sigma_2 \end{vmatrix}}{\begin{vmatrix} \boldsymbol\Sigma_1 \end{vmatrix}}} + \frac{1}{2} \operatorname{tr} \left( \boldsymbol\Sigma_2^{-1} \boldsymbol\Sigma_1 \right) - \frac{n}{2} +  \frac{1}{2}\left( \boldsymbol\mu_2 - \boldsymbol\mu_1 \right)^T \boldsymbol\Sigma_2^{-1} \left( \boldsymbol\mu_2 - \boldsymbol\mu_1 \right),\\
    d_{\text{KL}}^{\text{sym}}\left(P_1, P_2\right) =  \frac{d_{\text{KL}}\left(P_1, P_2\right) + d_{\text{KL}}\left(P_2, P_1\right)}{2}, 
\end{gather}

\noindent where $n$ is the dimension of the multivariate Gaussians.

\paragraph{Bhattacharyya.} 

\citep{bhattacharyya1943measure, kashyap2019perfect} Bhattacharyya distance measures the logarithmic overlap between two probability distributions based on the geometric mean of their probabilities. Bhattacharyya distance is not a proper metric, as it does not satisfy the triangle inequality. With multivariate Gaussian distributions, it can be computed as follows:
\begin{equation}
    d_{\text{Bhattacharyya}} = \frac{1}{8} \left( \boldsymbol\mu_1 - \boldsymbol\mu_2 \right)^T \left( \frac{\boldsymbol\Sigma_1 + \boldsymbol\Sigma_2 }{2} \right)^{-1} \left( \boldsymbol\mu_1 - \boldsymbol\mu_2 \right) + \frac{1}{2} \ln{\left( \frac{\begin{vmatrix} \frac{\boldsymbol\Sigma_1 + \boldsymbol\Sigma_2}{2} \end{vmatrix}}{\sqrt{\begin{vmatrix} \boldsymbol\Sigma_1 \end{vmatrix} \begin{vmatrix} \boldsymbol\Sigma_2 \end{vmatrix} }}\right)}.
\end{equation}

%% file: appendix/equivalence_classes.tex
\subsection{Equivalence Classes}
\label{sec:equivalence_classes}
BayesCompare metrics are invariant to certain transformations. These are listed here in detail. In the definitions, $\X \in \mathbb{R}^{n \times k}$ is the activations of a DNN layer with $k$ neurons for a list of $n$ stimuli and the kernel matrix for it is $\mathbf{K_{X}}=\cov$.

\paragraph{Orthogonal transformations.} Since BayesCompare metrics rely on kernel matrices, they are invariant to orthogonal transformations, including permutations and rotations of feature space. For an orthogonal transformation, $\mathbf{Q}\in \mathbb{R}^{k \times k}$, $\mathbf{Q}\mathbf{Q}^T=\mathbf{I}$. Then, for the transformed activations, $\mathbf{\hat{X}} = \mathbf{X}\mathbf{Q}$, the corresponding kernel matrix is,

\begin{equation}
   \mathbf{K}_{\hat{X}} = \mathbf{\hat{X}}\mathbf{\hat{X}}^T = \mathbf{X}\mathbf{Q}\mathbf{Q}^T\mathbf{X}^T =\cov = \mathbf{K_{X}}
\end{equation}

This set of equivalences is common to all metrics based on kernel matrices, such as CKA and RSA.

\paragraph{Scale invariance.} Kernel matrices are trace-normalized before computing distances. Therefore, two metrics can yield the same distance if and only if $\boldsymbol\Sigma_1 = \boldsymbol\Sigma_2$, $\boldsymbol\Sigma$ as in Eq. \ref{eq:pred_dist_w_b}, which is equivalent to $\frac{\mathbf{\tilde{K}_1}}{\operatorname{tr}(\mathbf{\tilde{K}_1})} = \frac{\mathbf{\tilde{K}_2}}{\operatorname{tr}(\mathbf{\tilde{K}_2})}$. For a scaled activation $\mathbf{X'} = c \mathbf{X}$, kernel matrix is $\mathbf{{K}_{X'}} = \mathbf{X'} \mathbf{X'}^T = c^2\cov$. Then,  

\begin{equation}
     \frac{\mathbf{K_{X'}}}{\operatorname{tr}(\mathbf{K_{X'}})} =  \frac{c^2\cov}{\operatorname{tr}(c^2\cov)} =  \frac{\cov}{\operatorname{tr}(\cov)} = \frac{\mathbf{K_{X}}}{\operatorname{tr}(\mathbf{K_{X}})} \quad \text{for} \quad c\in\mathbb{R} \setminus \{0\}
\end{equation}

This invariance is also common with CKA. BayesCompare is, however, sensitive to the distance of individual patterns to the origin. CKA removes this information with double-centering, and RSA removes it by converting the Gram matrix to distances. Hence, the BayesCompare measures have a smaller equivalence class than those of the methods in the literature.

%% file: appendix/experiment_resources.tex
\subsection{Resources for Experiments}
\label{sec:resources_for_experiments}
To obtain activations from neural networks and compute distance matrices with different methods, we used an HPC cluster node with 2 AMD Rome CPUs, each with 64 cores @ 2.6 GHz and the node has 512 GB of RAM. Depending on the number of images and the architecture size, covariance matrix extraction takes between 2 minutes and a couple of hours per architecture (including 5 instances). Distance computation also ranges from around 10 minutes to a couple of hours, depending on the method used. Therefore, all three experiments can be run in 4 to 5 days with similar computing resources.

%% file: appendix/models_and_trainings.tex
\subsection{Models and Training Variations}
\label{sec:models_and_training}

\begin{table*}[!ht]
    \caption{Trained models with differences in their training recipes, other than different random initializations, Top-1 accuracies on ImageNet1k validation set, and selected layers from each model. Resnet50 instances are trained using four Tesla V100 SXM2 graphics cards (32GB) and all other model instances are trained using four NVIDIA Ampere graphics cards (40GB) on one HPC cluster node. The intermediate layer activations are obtained using TorchLens (ver. 0.1.36, GPL-3.0 License) \cite{taylor2023extracting}. Training durations per model instance were as follows: ResNet:$\sim$1 day, ViT:$\sim$11 days, Swin:$\sim$1 day, Swin V2:$\sim$4 days, ConvNeXt:$\sim$2 days, EfficientNet:$\sim$4 days.
    }
    \label{tab:models_and_trainings}
    \centering
\resizebox{\linewidth}{!}{
\rowcolors{2}{white}{Gray}
\begin{tabular}{llcl} 
\toprule
Model Architecture 		& Training Variety  & Accuracy (Top-1) & \multicolumn{1}{c}{Selected Layer}  \\ 
\midrule \cellcolor{white}  
    			        	& -  & 76.01\\
    			        	& -  & 76.38\\\cellcolor{white} 
    			        	& Learning Rate and Augmentation Policy & 76.52\\
    			        	& Learning Rate and Augmentation Policy   & 76.78\\
 \multirow{-5}{*}{ResNet50 \cite{resnet}} \cellcolor{white}         	& Pre-trained by PyTorch    & 80.90 &  \multirow{-5}{*}{Last ReLU in each block} \cellcolor{white} \\
\midrule \cellcolor{white}  
    			        	& -  & 80.73\\\cellcolor{white} 
    			        	& -  & 80.69\\
    			        	& Augmentation Policy & 80.59\\\cellcolor{white} 
    			        	& Augmentation Policy   & 79.01\\
 \multirow{-5}{*}{ViT-B/16 \cite{vit}} & Pre-trained by PyTorch    & 81.00 &  \multirow{-5}{*}{Last Layernorm in each block}\cellcolor{white} \\
\midrule \cellcolor{white}  										
    			        	& -  & 81.45\\
    			        	& -  & 81.51\\\cellcolor{white} 
    			        	& Augmentation Policy & 81.53\\
    			        	& Augmentation Policy and Interpolation  & 81.08\\\cellcolor{white} 
 \multirow{-5}{*}{Swin Transformer Tiny \cite{swint}}         	& Pre-trained by PyTorch    & 81.50 &  \multirow{-5}{*}{First Layernorm in each block}\cellcolor{white} \\
\midrule							
    			        	& -  & 83.69\\\cellcolor{white} 
    			        	& -  & 83.53\\
    			        	& Augmentation Policy & 83.45\\\cellcolor{white} 
    			        	& Augmentation Policy and Interpolation  & 83.22\\
 \multirow{-5}{*}{Swin Transformer V2 Small \cite{swin_v2}}         	& Pre-trained by PyTorch    & 83.70&  \multirow{-5}{*}{First Add in each block}\cellcolor{white} \\
\midrule					
\cellcolor{white}           & -  & 81.31\\
    			        	& Training Duration  & 81.27\\
 \cellcolor{white}          & Augmentation Policy & 81.44\\
    			        	& Augmentation Policy and Interpolation  & 81.12\\
 \multirow{-5}{*}{ConvNeXt Tiny \cite{convnext}}  \cellcolor{white}    	& Pre-trained by PyTorch    & 82.52&  \multirow{-5}{*}{The Add in each block}\cellcolor{white} \\
\midrule							
    			        	& -  & 83.76\\
\cellcolor{white}        	& -  & 83.65\\
    			        	& Augmentation Policy & 83.42&  \multirow{-1.5}{*}{\shortstack[l]{The Add in each block if exists, \\ Batchnorm otherwise}}\cellcolor{white} \\
\cellcolor{white}       	& Augmentation Policy and Interpolation  & 83.35\\
 \multirow{-5}{*}{EfficientNet V2 Small \cite{efficientnetv2}}         	& Pre-trained by PyTorch    & 84.20 \\
 
\bottomrule
\end{tabular}
}
\end{table*}

%% file: appendix/distance_matrices.tex
\newpage
\subsection{Distance Matrices}
\label{sec:distance_matrices}
\begin{figure}[h]
\begin{center}
    \includegraphics[width=0.95\columnwidth]{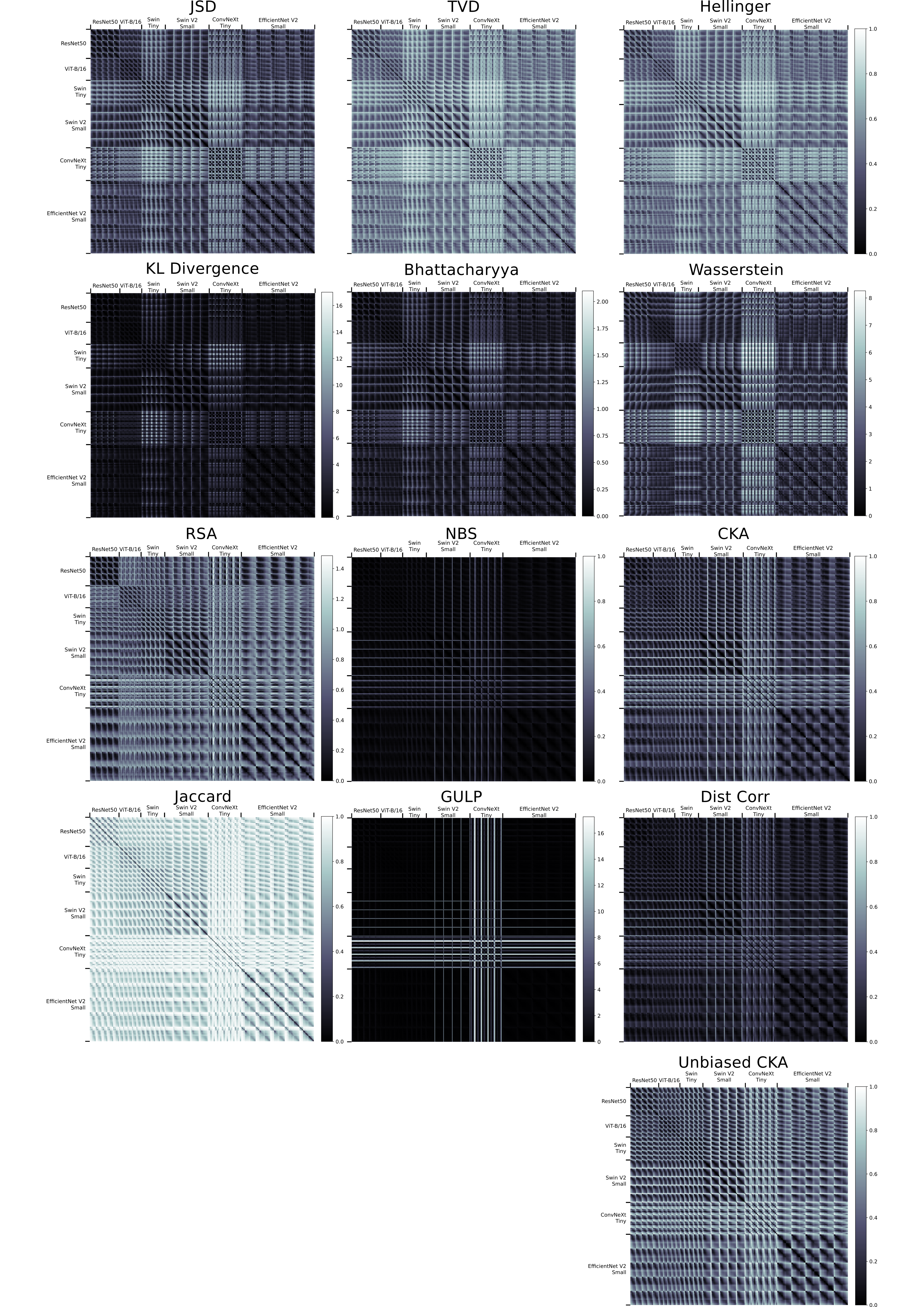}
  \end{center}
  \captionof{figure}{Distance matrices for all methods and all instances of all architectures. Each architecture has 5 instances. $b=0.01$ noise level is shown for BayesCompare metrics, obtained for Experiment 1.}
  \label{fig:full_dist_mtx}
\end{figure}

\newpage
\begin{figure}[h]
\begin{center}
    \includegraphics[width=\columnwidth]{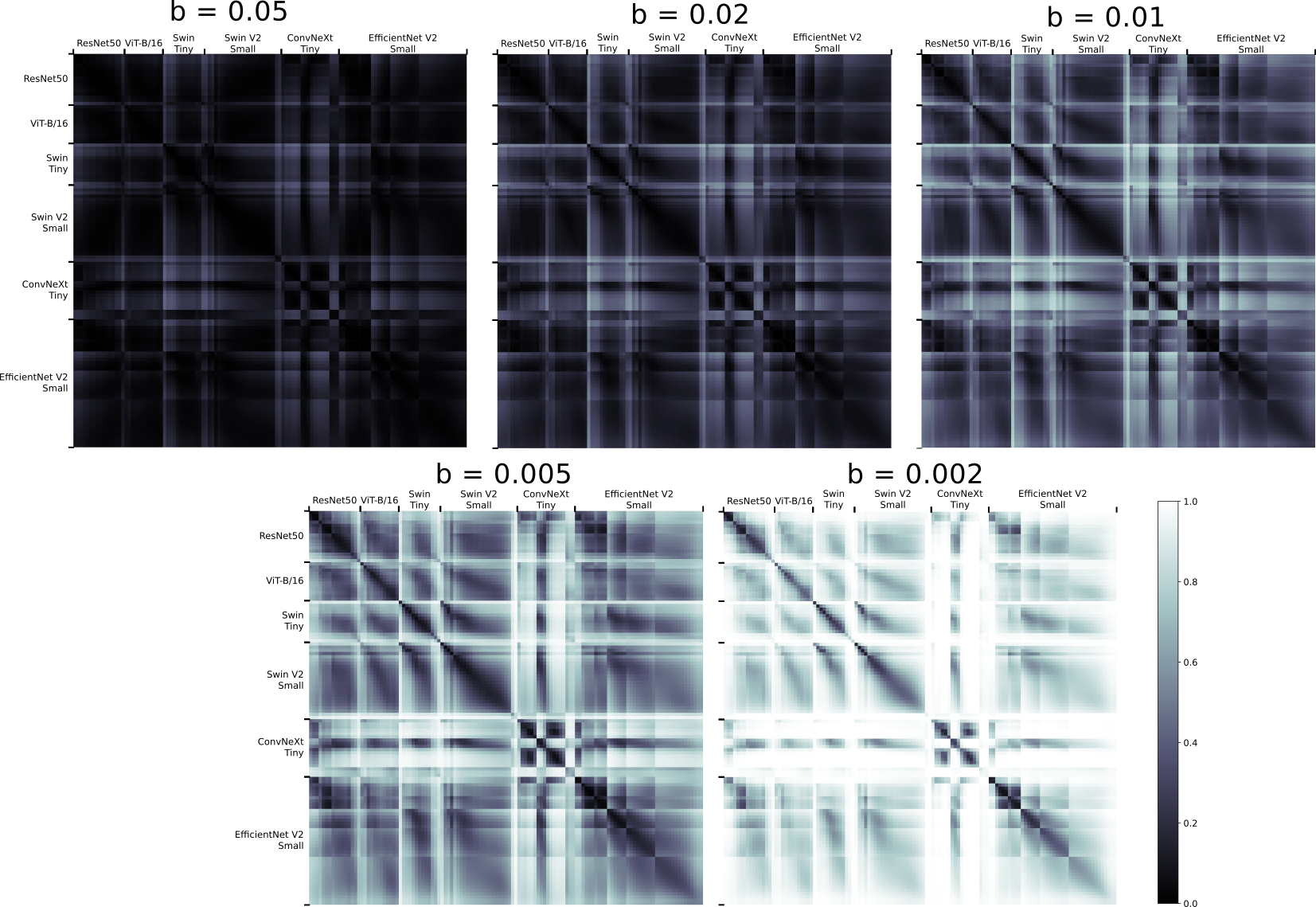}
  \end{center}
  \caption{Effects of additive noise on JSD, one of the bounded metrics in BayesCompare, shown on the distance matrices averaged over instances, obtained for Experiment 1.}
  \label{fig:noise_effects}
\end{figure}

%% file: appendix/experiment1.tex
\newpage
\subsection{Experiment 1}
\subsubsection{Statistical Test Results}
\label{sec:statistics_on_exp1}
We computed a Wilcoxon signed-rank test over the silhouette scores obtained for 100 different 1000-image subsets of MS COCO. In other words, we have computed the statistical tests on the silhouette scores obtained from the distance matrices for Exp 3 (only those with $n=1000$ and $b=0.05$). We applied this test both on the unranked and ranked distance matrices, and the result of the latter is shown in Fig.~\ref{fig:ranked_results}A.
\begin{figure}[h]
\begin{center}
    \includegraphics[width=\columnwidth]{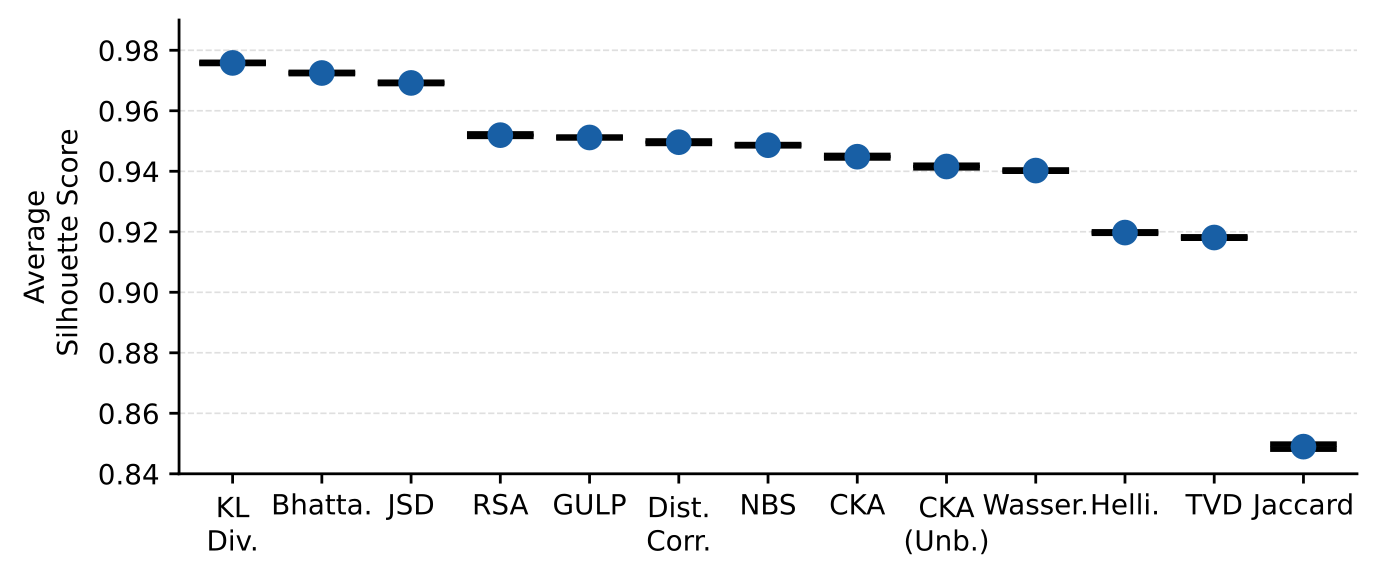}
  \end{center}
  \captionof{figure}{Mean silhouette scores over 100 random image sets with with $n=1000$ and $b=0.05$, without rank transformation. Error bars show standard deviation. All pairs of metrics are significantly different from each other ($p<.05$, Bonferroni corrected).}
  \label{fig:exp1_statistics}
\end{figure}

\begin{figure}[h]
\begin{center}
    \includegraphics[width=\columnwidth]{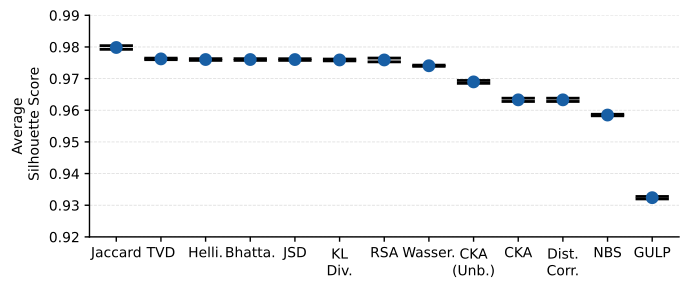}
  \end{center}
  \captionof{figure}{Mean silhouette scores over 100 random image sets with with $n=1000$ and $b=0.01$, after rank transformation. Error bars show standard deviation. All pairs of metrics are significantly different from each other, except for JSD, Hellinger, Bhattacharyya and RSA; RSA and KL Divergence; and distance correlation and CKA ($p<.05$, Bonferroni corrected).}
  \label{fig:exp1_statistics_bval100}
\end{figure}

Fig. \ref{fig:exp1_statistics_bval100} shows the results of the same statistical analysis as in Fig.~\ref{fig:exp1_statistics} on the ranked distance matrices, with noise level $b=0.01$. 

%% file: appendix/experiment2.tex
\newpage
\subsection{Experiment 2}
\subsubsection{Layer Monotonicity under different Noise Levels}
\label{sec:layer_monotonicty_appendix}
Results for the layer monotonicity experiment with noise levels $\sigma_{\epsilon}^2 = [0.95, 0.91, 0.83, 0.67]$ ($b=[0.02, 0.01, 0.005, 0.002]$) are shown in this section while the result for $\sigma_{\epsilon}^2 = 0.98$ ($b=0.05$) is shown in the main text, Fig. \ref{fig:exp2_layer_monotonicity_results}. The best results for this experiment are obtained with $\sigma_{\epsilon}^2 = 0.67$ ($b=0.002$).

\begin{figure}[h]
\begin{center}
    \includegraphics[width=0.9\columnwidth]{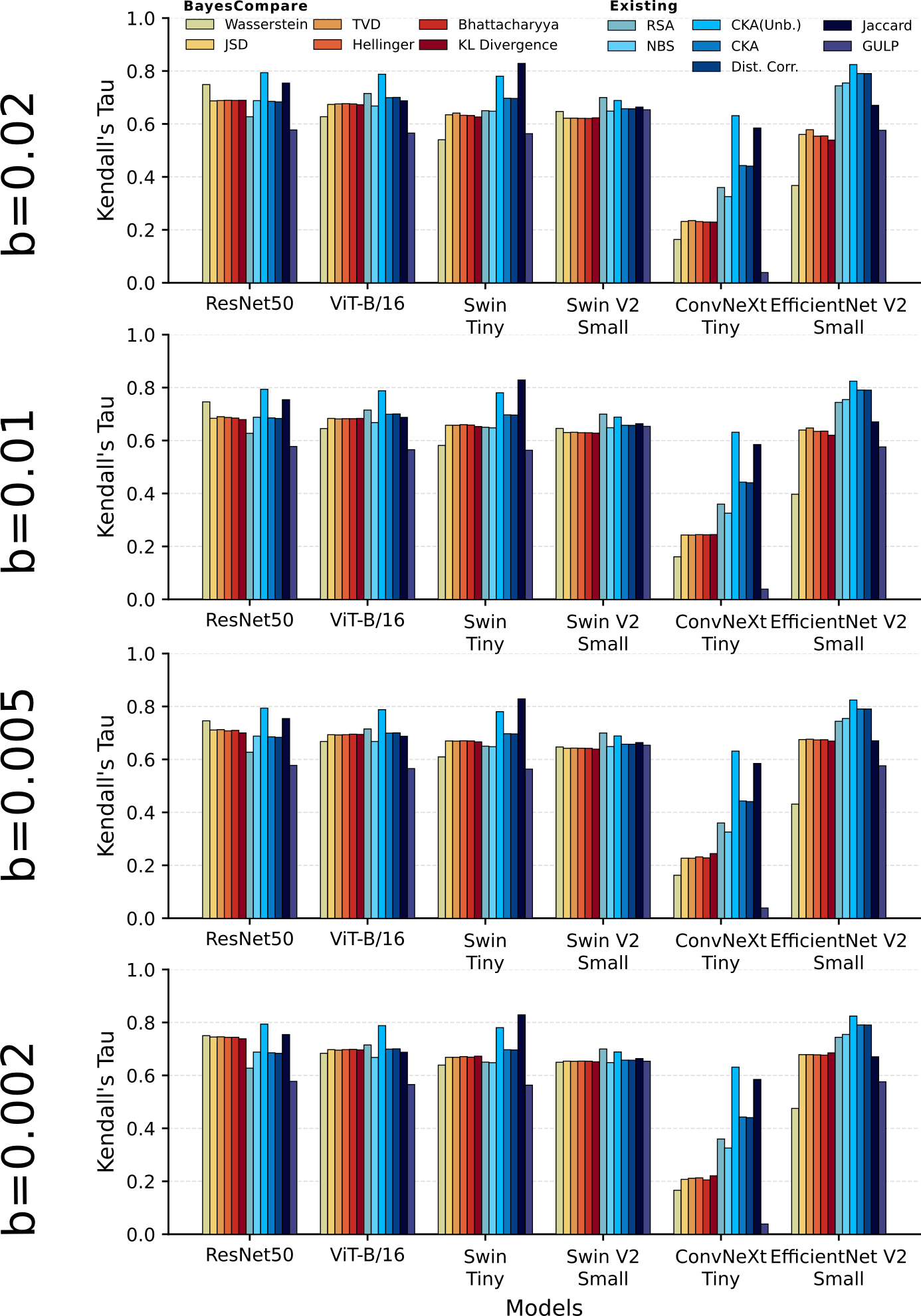}
  \end{center}
  \captionof{figure}{Layer monotonicity preservation capacity of metrics with different noise levels.}
  \label{fig:layer_monotonicty_with_noise_levels}
\end{figure}

%% file: appendix/experiment3.tex
\newpage
\subsection{Experiment 3}
We conduct the consistency experiment with an additional noise level $\sigma_{\epsilon}^2 = 0.91$ ($b=0.01$). The results for noise level  $\sigma_{\epsilon}^2 = 0.98$ ($b=0.05$) are shown in the main text in Fig. \ref{fig:exp3_consistency_results}.

\begin{figure}[h]
\begin{center}
    \includegraphics[width=0.8\columnwidth]{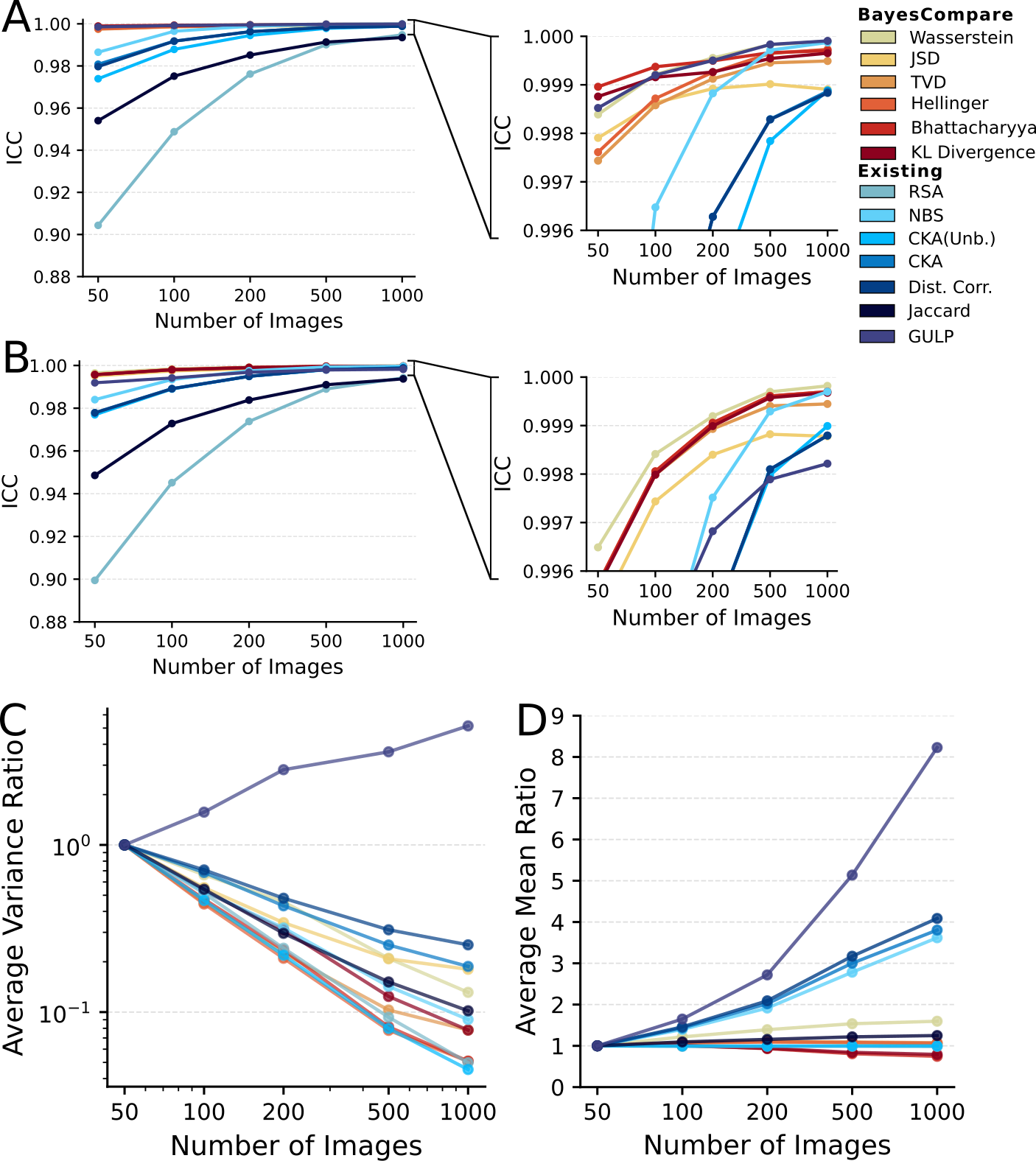}
  \end{center}
  \caption{Consistency across image sets and sizes with noise level $\sigma_{\epsilon}^2 = 0.91$ ($b=0.01$). A: ICC scores as a measure of consistency across random sets of different sizes, without rank transform. B: ICC scores as a measure of consistency across random sets of different sizes, after rank transform. C: Average variance of distances for different set sizes, divided by the variance at $n=50$. D: Average mean distance for different set sizes divided by the mean for $n=50$.}
  \label{fig:consistency_w_diff_noise_levels}
\end{figure}

%% file: appendix/experiment4.tex
\newpage
\subsection{Experiment 4}
\label{sec:funct_analysis}
\paragraph{Training probes.} We train $\ell_2$-regularized logistic regression classifiers for each selected layer of each architecture pretrained by TorchVision, using the CUB-200-2011 dataset. Because we use intermediate-layer representations, we compute sparse random projections of these representations. We use these projected representations as inputs to the probes. We then test probe performance on the CUB test set to ensure the probes learn a mapping between the representations and bird-species classes. We use the train-test split provided in the dataset. 

In the early layers, probe performance is very low, as expected, since these layers' representations do not yet contain class information. We observe a gradual increase in probe performance as we go deeper into the network. At the last layer, probes reach around $60\%$ accuracy for all networks, except for ViT-B/16. For ViT, the highest accuracy is at the 10th block's layernorm layer, around $37\%$.

\paragraph{Functional Similarity.} The prediction classes for each test set image are vectorized for each layer. We then use these vectors, with elements between 1 and 200 for 200 classes, to compute Cohen's Kappa and measure how much they agree on class labels. We use these Kappa values as the functional similarity score between layers.

\paragraph{Representational Similarity.} For the representational similarity, we consider 3 different datasets: (i) MSCOCO unlabeled 2017 set as in the other experiments, (ii) CUB train set and (iii) CUB test set. These sets are ordered by generalizability with respect to the functional similarity task computed on the CUB test set. Only the distances between the selected layers of the TorchVision pretrained networks are used. For BayesCompare, we show the results for noise level $\sigma_{\epsilon}=0.002$.

\begin{figure}[h]
\begin{center}
    \includegraphics[width=0.67\columnwidth]{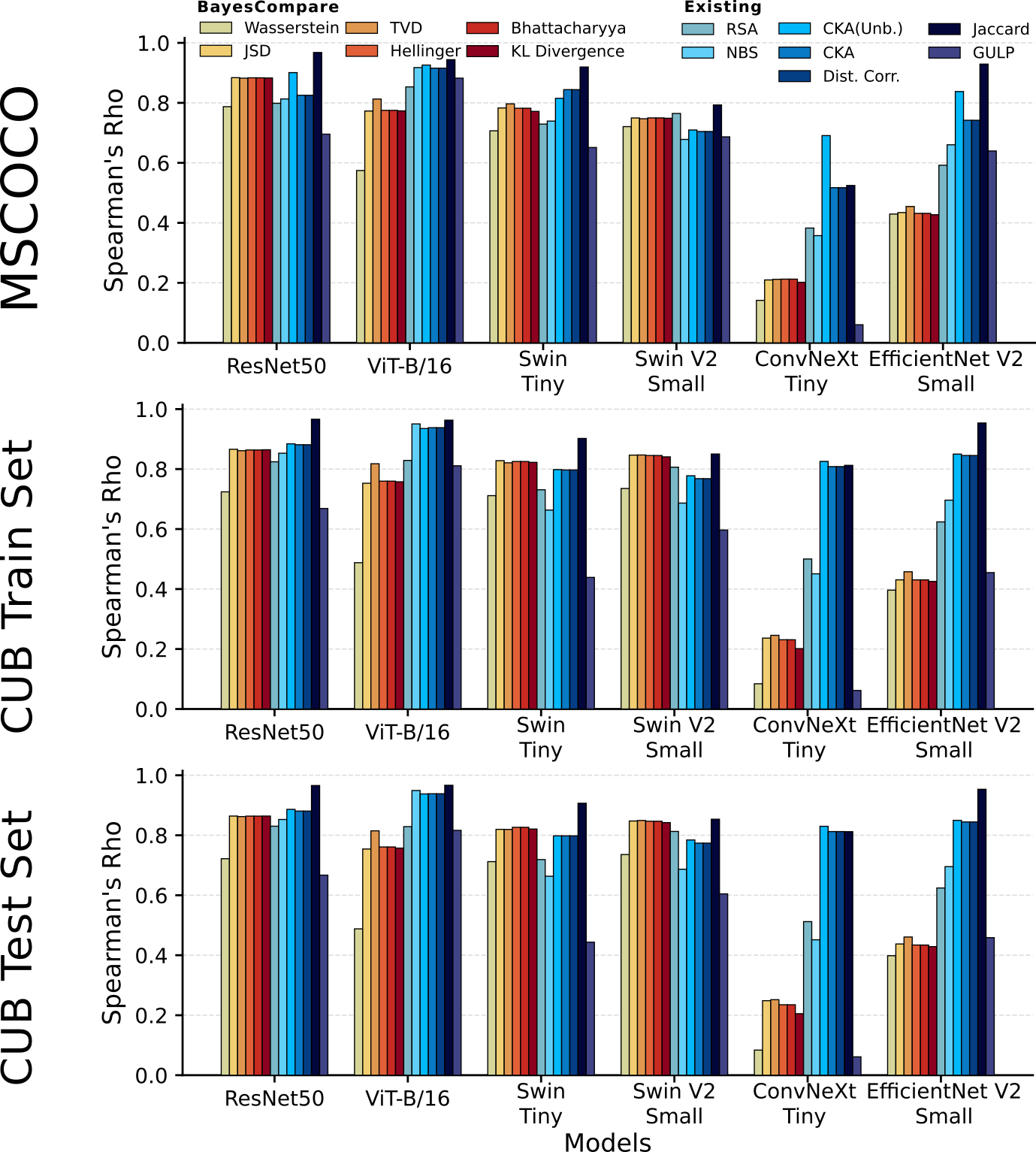}
  \end{center}
  \captionof{figure}{Generalization performance of metrics on MSCOCO, CUB training and test sets.}
  \label{fig:mscoco_cub_train_test_generalization}
\end{figure}

\paragraph{Relating Functional and Representational Similarity.} We compute the rank correlation, Spearman's $\rho$, between the functional similarity scores (Cohen's Kappa) and the representational similarity from our metrics for each model. MSCOCO results are shown in Fig. \ref{fig:functional_sim_results} but for comparison purposes, they are shown here again with the CUB training and test set results in Fig. \ref{fig:mscoco_cub_train_test_generalization}.

